\documentclass[10pt,twocolumn,letterpaper]{article}

\usepackage[pagenumbers]{cvpr} %

\usepackage[final]{microtype}
\usepackage{caption}
\AtBeginDocument{%
  \setlength{\textfloatsep}{17.5pt}     %
  \setlength{\dbltextfloatsep}{17pt}  %
  \setlength{\intextsep}{20pt}        %
  \setlength{\floatsep}{20pt}         %
  \setlength{\dblfloatsep}{20pt}      %
}

\usepackage{xspace}
\newcommand{\narrowtexttt}[1]{\scalebox{0.9}[0.98]{\texttt{#1}}}

\newcommand\ours{\narrowtexttt{\textbf{ProLA}}\xspace}

\newcommand{\oursbg}{\cellcolor[gray]{0.95}}
\usepackage{adjustbox}
\usepackage[most]{tcolorbox}

\newtcolorbox{rqbox}{
    colback=black!5,
    colframe=black,
    boxrule=0.5pt,
    arc=2mm,
    left=8pt,
    right=8pt,
    top=3pt,
    bottom=3pt,
    before skip=8pt,
    after skip=8pt
}

\definecolor{cvprblue}{rgb}{0.21,0.49,0.74}
\usepackage[pagebackref,breaklinks,colorlinks,allcolors=cvprblue]{hyperref}

\def\confName{CVPR}
\def\confYear{2027}

\title{ProLA: Proprioception-Aware Low-Rank Adaptation for \\
Vision-Language-Action Models}

\author{
Josep Marques\textsuperscript{1,*} \quad
Aecheon Jung\textsuperscript{2,*} \quad
Woohyeok Bang\textsuperscript{2} \quad
Soyun Choi\textsuperscript{2} \\
Seunggyu Kim\textsuperscript{1} \quad
Taekyung Kim\textsuperscript{3} \quad
Sunwoo Lee\textsuperscript{4} \quad
Sungeun Hong\textsuperscript{1,\dag} \\[0.4em]
\textsuperscript{1}Department of Applied Artificial Intelligence, Sungkyunkwan University \\
\textsuperscript{2}Department of Immersive Media Engineering, Sungkyunkwan University \\
\textsuperscript{3}NAVER AI Lab \quad
\textsuperscript{4}Inha University
}

\usepackage{graphicx} %
\usepackage{booktabs,tabularx,array,multirow, amsmath}
\usepackage[table]{xcolor}

\definecolor{avggray}{RGB}{242,242,242}
\definecolor{ourslavender}{RGB}{239,233,250}
\definecolor{redavggray}{RGB}{225,215,242}

\begin{document}
\maketitle
\begin{NoHyper}
{\renewcommand{\thefootnote}{*}\footnotetext{Equal contribution.}}
{\renewcommand{\thefootnote}{\dag}\footnotetext{Corresponding author.}}
\end{NoHyper}
\begin{abstract}

Effective adaptation of Vision-Language-Action (VLA) models depends on how well adapters exploit each input modality. Vision and language describe the scene and the goal, whereas proprioception captures the robot's current physical configuration. Existing methods improve adaptation capacity and multimodal processing but pay little attention to how the modalities differ in dimensionality and scale. Our analysis shows that existing adapters barely use proprioception, which accounts for less than 5\% of their output. Yet precise skills such as pushing or grasping small objects depend on the robot's exact state. To address this, we propose \ours, a proprioception-aware low-rank adaptation method. Our method gives each modality its own low-rank space and balances the scale of the compressed modality features, so that proprioception is no longer outweighed by the much larger visual and language inputs. A lightweight gate then reweights the modalities at each flow timestep. Across three LIBERO suites, our approach improves the average success rate over LoRA by 5.6 percentage points (\%p) at comparable parameter counts, and by up to 18.8\%p on state-critical tasks. Adding proprioception to the adapter improves \ours by 5.0\%p, whereas it changes existing adapters by at most 0.6\%p. On four real-world tasks, our method raises the average success rate from 27\% with LoRA to 40\%. Project page: \url{https://aim-skku.github.io/ProLA/}
\end{abstract}

\section{Introduction}
\label{sec:intro_vla}

\begin{figure}[t]
  \centering
  \includegraphics[width=0.7\linewidth]{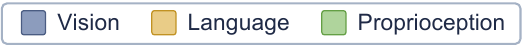}\\[2pt]
  \begin{subfigure}[b]{0.333\linewidth}
    \centering
    \includegraphics[width=\linewidth]{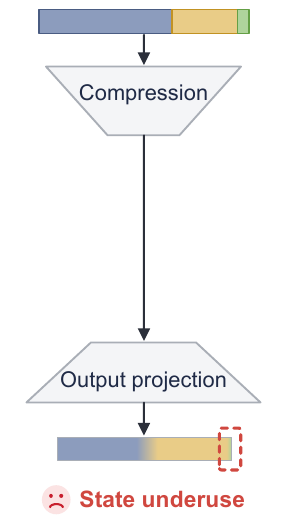}
    \caption{Shared projection}
    \label{fig:teaser_shared}
  \end{subfigure}\hfill
  \begin{subfigure}[b]{0.333\linewidth}
    \centering
    \includegraphics[width=\linewidth]{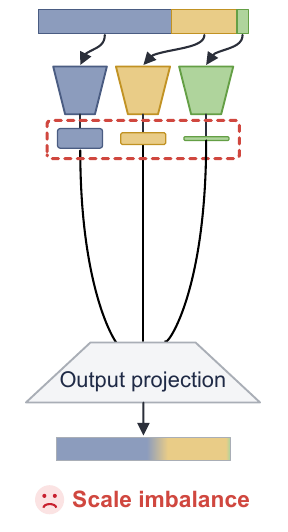}
    \caption{Separated projection}
    \label{fig:teaser_separated}
  \end{subfigure}\hfill
  \begin{subfigure}[b]{0.333\linewidth}
    \centering
    \includegraphics[width=\linewidth]{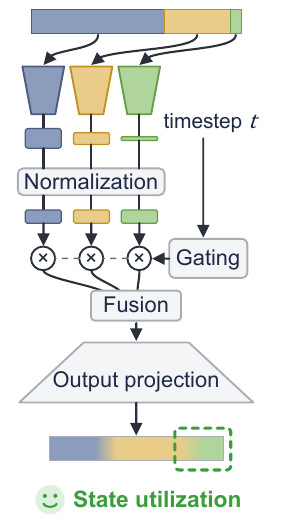}
    \caption{\ours (Ours)}
    \label{fig:teaser_ours}
  \end{subfigure}
\caption{
    \textbf{Comparison of low-rank adaptation structures for VLA multimodal conditioning.}
    (a) A shared projection suppresses proprioception's contribution.
    (b) Separate projections give each modality its own path, but differences in scale and relevance remain.
    (c) \ours brings the modalities to a comparable scale and adaptively weights them during action generation, giving proprioception a larger role.
}
\vspace{-3mm}
  \label{fig:teaser}
\end{figure}

\vspace{2mm}
A robot can identify the target object and understand the goal, yet still fail to grasp it, since execution also depends on its current physical configuration. Vision-language-action (VLA) models generate actions from images, language instructions, and proprioception~\cite{nvidia2025gr00tn1openfoundation,pmlr-v305-black25a, shukor2025smolvla}, where proprioception directly measures the robot's state~\cite{black2024pi0, chi2023diffusion}. Pretraining on large-scale robot and human demonstrations gives VLA models broad manipulation skills~\cite{open_x_embodiment_rt_x_2023,khazatsky2024droid}, but reliable deployment often requires task-specific fine-tuning~\cite{kim2025fine, ferchau2026efficiency}.
Its effectiveness thus depends on how well it exploits these complementary inputs.

Low-Rank Adaptation (LoRA) is widely used for parameter-efficient fine-tuning of VLA models~\cite{hu2022lora, kim2025fine,ferchau2026efficiency}. Its variants improve update capacity~\cite{singhal2026abba, bhardwaj2024sparse,albert2025randlora}, rank allocation~\cite{zhang2023adaptive}, and multimodal processing~\cite{NEURIPS2025_c8d606e3, Zhang_2026_CVPR}. However, these improvements do not necessarily ensure that compact proprioceptive features contribute effectively to adaptation. 
In a shared low-rank projection, low-dimensional proprioception (\eg, 16 dimensions) is projected together with far larger visual and language representations, so its contribution is easily suppressed (\Cref{fig:teaser_shared}).
Simply separating the modalities does not resolve this either, because their features still differ in scale (\Cref{fig:teaser_separated}). This raises a fundamental question:
\textit{Do existing adapters turn access to proprioception into better robot control?}

\begin{figure}[t]
  \centering
  \includegraphics[width=\linewidth]{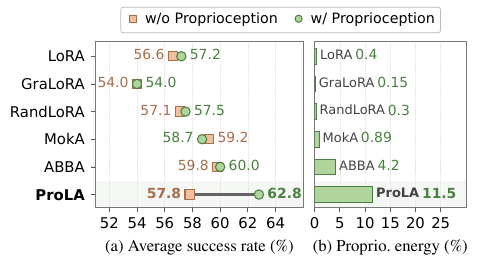}
  \caption{
    \textbf{Effect of proprioception during VLA adaptation.}
    (a) Average success of adapters trained with and without proprioception; the frozen base policy always receives all modalities.
    (b) Share of adapter output energy from proprioception (\Cref{sec:analysis}).      
    Access to proprioception does not guarantee its effective use; \ours uses it better and improves task performance.
  }
  \vspace{-2mm}
  \label{fig:state_access}
\end{figure}

Our analysis reveals that access to proprioception does not guarantee its effective use (\Cref{fig:state_access}). 
Feeding proprioception to existing adapters changes their success rate by at most 0.6\%p; in both settings, the frozen base policy still receives all modalities. 
Moreover, proprioceptive features account for less than 5\% of the learned adapter updates. 
We argue that this underuse limits adaptation, because precise skills such as pushing or grasping small objects require actions informed by the robot's physical configuration.%

To address this, we propose \textbf{Pro}prioception-aware \textbf{L}ow-rank \textbf{A}daptation (\ours), which lets VLA policies effectively exploit proprioception during adaptation. 
Our approach compresses vision, language, and proprioception independently and normalizes them to comparable scales. 
A lightweight gating network then reweights them before fusion, conditioned on feature-magnitude summaries and the flow timestep.
This design allows compact proprioceptive features to contribute meaningfully to the update while preserving adaptive weighting across modalities.

We evaluate our method against nine parameter-efficient baselines on three LIBERO suites. 
At comparable parameter counts, it achieves an average success rate of 62.8\%, compared with 57.2\% for LoRA and 60.0\% for the strongest baseline.
Unlike existing adapters, our method clearly benefits from proprioception, gaining 5.0\%p when it is provided.
It also outperforms LoRA by up to 18.8\%p on state-critical tasks and raises the average real-world success rate from 27\% (LoRA) to 40\%.

Our main contributions are as follows:
\begin{itemize}
    \item We identify proprioception underuse in existing VLA adaptation methods and link it to structural limitations in handling modalities with different dimensionalities and feature scales.
    \item We propose \ours, a proprioception-aware low-rank adaptation method that better exploits proprioception by accounting for modality differences.
    \item On three LIBERO suites, \ours achieves the highest average success rate among nine parameter-efficient baselines at both parameter budgets, and it improves performance on all four real-world tasks.
 
\end{itemize}

\section{Related Work}
\label{sec:rel_work}

\begin{figure*}[t]
    \centering
    \includegraphics[width=.92\textwidth]{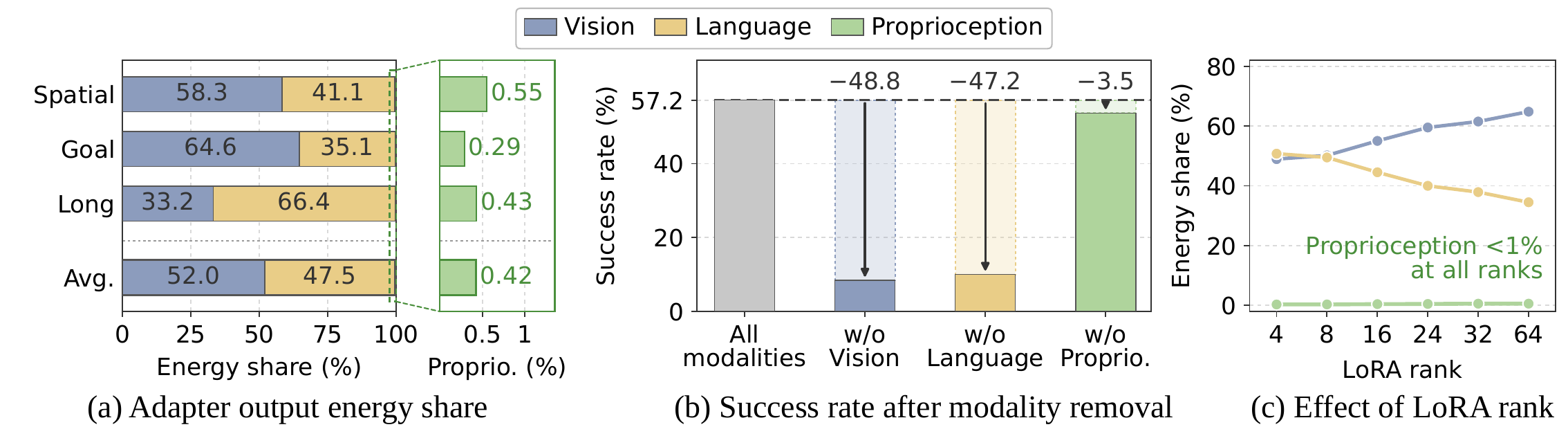}
    \caption{
        \textbf{Modality analysis of LoRA.}
        (a) Share of adapter output energy attributed to each modality across three LIBERO suites.
        (b) Change in task success when each modality is removed only from the LoRA adaptation path at inference; the frozen base policy still receives all modalities.
        (c) Modality-wise output energy shares across LoRA ranks.
        In the shared projection, compact proprioceptive features are overshadowed by vision and language features, which limits their contribution to robot control.
    }
    \label{fig:lora_modality_analysis}
\end{figure*}

\subsection{Parameter-Efficient Adaptation}
LoRA~\cite{hu2022lora} trains a low-rank adapter alongside frozen pretrained weights.
Subsequent variants allocate rank adaptively~\cite{zhang2023adaptive, valipour-etal-2023-dylora}, increase the effective rank~\cite{ICLR2025_48c368f1, albert2025randlora, bhardwaj2024sparse, singhal2026abba}, or decouple the direction and magnitude of the update~\cite{liu2024dora, bini2025decoupling}.
Others improve initialization~\cite{meng2024pissa, wang2024lora}, use activations~\cite{11443612}, or finer-grained blocks~\cite{jung2025gralora}, or rescale the learning rates of the two low-rank matrices~\cite{hayou2024lora}.
Conditional methods adapt the update to the denoising step~\cite{soboleva2026t} or mix multiple adapters~\cite{wu2024mixture, tian2024hydralora}.
However, these methods do not explicitly account for differences in dimensionality and scale between input modalities, leaving proprioceptive features underused.
Increasing the rank does not change this either (Fig.~\ref{fig:lora_modality_analysis}c).
In contrast, our method balances the input modalities at each timestep, which is orthogonal to these improvements.

\subsection{Modality-Aware Adaptation}
Multimodal models often underuse some modalities, and early work addresses this by rebalancing gradients during training~\cite{wang2020makes, peng2022balanced, pmlr-v162-wu22d}.
For multimodal language models, HALoRA~\cite{Zhang_Meng_Ren_Wang_2026} distributes parameter budgets across modalities, IMoD~\cite{Zhang_2026_CVPR} separates modality-specific and shared parameters, and MokA~\cite{NEURIPS2025_c8d606e3} compresses each modality separately and adds cross-attention between text and non-text features.
These methods treat modalities as comparable semantic sources and assign each its own parameters so that none is ignored.
In robot policies, however, proprioception carries little semantic content yet directly determines the next action.
Dedicated parameters alone do not ensure that it influences the adapter's output; in our experiments, separation alone brings no gain over LoRA.
We therefore rescale each modality to a common scale, and a gate then reweights them by their original magnitudes and the current timestep.
In this way, input scale informs the weighting instead of dominating the output.

\subsection{Proprioception in VLA Policies}
VLA policies incorporate proprioception in different ways.
CLARE~\cite{romer2026clare} concatenates it into a single conditioning vector, $\pi_0$~\cite{black2024pi0} feeds it to the action expert as a separate token, and OpenVLA-OFT~\cite{kim2025fine} adds a projected proprioceptive token to the vision-language input.
Fine-tuning studies~\cite{kim2025fine, ferchau2026efficiency} and adaptive-capacity adapters~\cite{11696052} further improve how these policies adapt.
At the policy level, vision-proprioception policies can over-rely on the robot state and miss visual cues~\cite{lu2026when}.
Inside the adapter, we observe the opposite: the state is accessible but barely affects the output.
These are compatible: a frozen policy can depend on the state while its adapter ignores it.
We target this adapter-level gap without changing the frozen policy or its inputs.
\section{Diagnosing LoRA in Robot Policies}
\label{sec:diagnosis}

\subsection{Preliminaries}

\paragraph{VLA Policies and Training.}
We consider a flow-based VLA policy conditioned on observations $o$ that consist of images, a language instruction, and the proprioceptive state~\cite{romer2026clare}.
The resulting conditioning vector contains 2,048 vision, 512 language, and 16 proprioceptive features.
The proprioceptive input concatenates two 8-dimensional robot states, each with end-effector position (3), axis-angle orientation (3), and gripper joint positions (2). 
Each state coordinate is min--max normalized to a nominal range of $[-1,1]$ using dataset statistics.
For an $H$-step expert action chunk $\mathbf a^\star$ with action dimension $d_a$, we form $\mathbf a_t=(1-t)\boldsymbol\xi+t\mathbf a^\star$, where $\boldsymbol\xi\sim\mathcal N(0,I)$ and $t\sim\mathcal U(0,1)$. The policy learns a velocity field $v_\theta$ via conditional flow matching~\cite{lipman2023flow}:
\begin{equation}
\label{eq:flow_matching}
\mathcal L_{\mathrm{FM}}(\theta)=\mathbb E\!\left[\frac{\left\|v_\theta(\mathbf a_t,t;o)-(\mathbf a^\star-\boldsymbol\xi)\right\|_F^2}{H d_a}\right].
\end{equation}
At inference, integrating this field from $t=0$ to $t=1$ transforms noise into an action chunk.

\paragraph{Low-Rank Adaptation.}
For downstream tasks, we freeze the pretrained weights and optimize only the adapter parameters with $\mathcal L_{\mathrm{FM}}$.
For a pretrained weight matrix $W_0 \in \mathbb{R}^{d_{\mathrm{out}} \times d_{\mathrm{in}}}$, LoRA learns a low-rank update
\begin{equation}
    \Delta W = \frac{\alpha}{r}BA,
\end{equation}
where $A \in \mathbb{R}^{r \times d_{\mathrm{in}}}$ and
$B \in \mathbb{R}^{d_{\mathrm{out}} \times r}$ are trainable
matrices, $r$ is the update rank, and $\alpha$ is a scaling factor. 

\begin{figure*}[t]
  \centering
  \includegraphics[width=\linewidth]{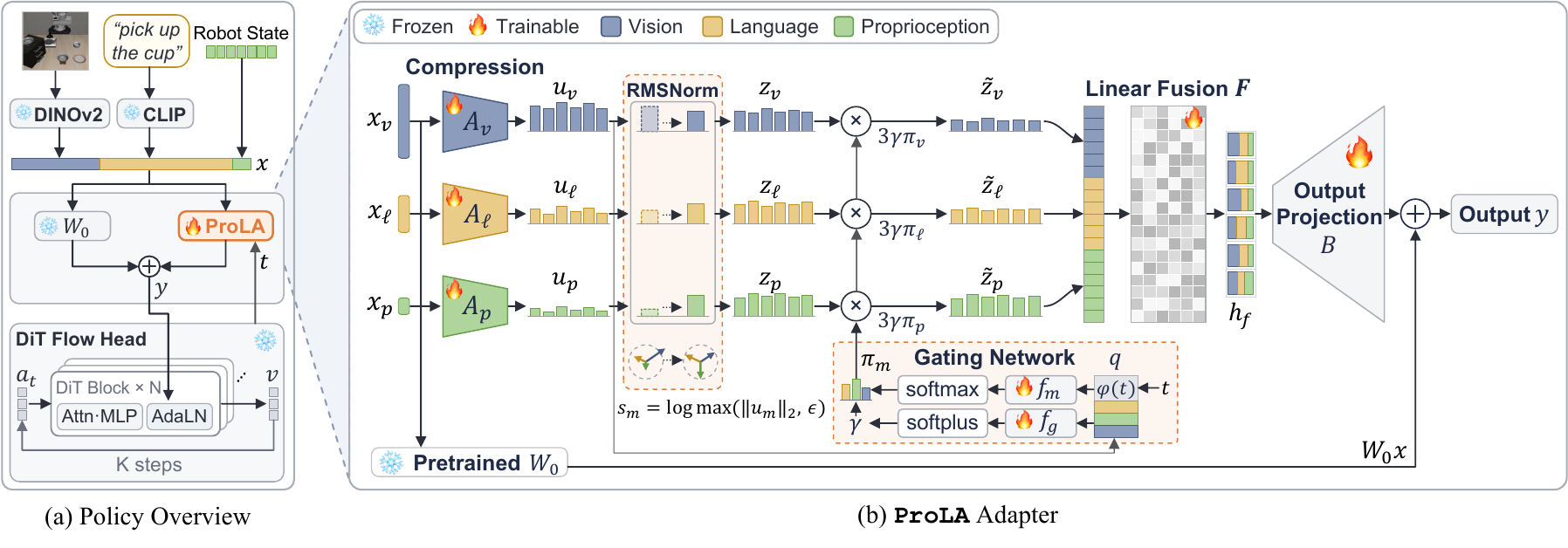}
    \caption{
        \textbf{Overview of \ours.}
        (a) The pretrained VLA policy conditions a frozen DiT flow head on DINOv2 visual features, CLIP language features, and the proprioceptive state; \ours adds a trainable residual branch alongside the frozen conditioning projection $W_0$.
        (b) \ours (i) compresses each modality into a low-rank representation and RMS-normalizes it to a comparable scale, (ii) gates the modalities with weights and a shared gain predicted from the flow timestep and pre-normalization feature magnitudes, and (iii) concatenates and fuses them into an update added to the output of $W_0$.
    }
  \label{fig:framework}
\end{figure*}

\subsection{Analysis}
\label{sec:analysis}

Proprioception directly describes the robot's physical configuration, which can guide how actions are adjusted during adaptation. However, its availability alone does not show how effectively an adapter uses it. We therefore examine whether a shared low-rank structure allows proprioception to contribute meaningfully to the learned corrections from three perspectives: modality-wise output contributions, the effect of removing each modality at inference, and the influence of adapter capacity.

\paragraph{Imbalanced Modality Contributions.}
Following prior work using LoRA output norms to assess adapter impact~\cite{lora-drop-2025,luo2026keeplora},
we first measure each modality's contribution to LoRA's output during simulation rollouts using modality-wise output energy\footnote{For each modality, we compute its contribution to the LoRA adapter output as $BA_{[:,I_m]}x_m$, where $I_m$ indexes the columns of $A$ corresponding to modality $m$ and $x_m$ is the input feature of that modality. Its energy share is the squared $\ell_2$ norm of this contribution divided by the sum over all modalities.}.
Proprioception accounts for less than $1\%$ of the summed modality-wise output energy across all three suites (\Cref{fig:lora_modality_analysis}(a)).
Although the relative contributions of vision and language vary substantially across suites, proprioception's share remains consistently small. In other words, the adapter's output energy is concentrated in vision and language, with little contribution from proprioception.

\paragraph{Behavioral Effect of Modality Removal.}
A small output contribution does not necessarily imply a small effect on robot control. 
We therefore examine how removing each modality from the adapter affects task success, while keeping all inputs to the frozen base policy intact. 
As shown in \Cref{fig:lora_modality_analysis}(b), removing proprioception from the adapter at inference reduces the average success rate by only 3.5\%p, compared with 47.2\%p and 48.8\%p for language and vision, respectively. 
This contrast indicates that LoRA relies far less on proprioception than on the other modalities when adapting the policy.
Because the frozen base policy still receives proprioception, these results reflect the adapter's reliance on the robot state rather than the importance of the state to the policy as a whole. 

\paragraph{Effect of Adapter Capacity.}
One might attribute the limited contribution of proprioception to insufficient adapter capacity. 
To test this, we compare modality-wise output energy across LoRA ranks. 
As shown in \Cref{fig:lora_modality_analysis}(c), proprioception's energy share remains below 1\% at all tested ranks.
Thus, increasing the capacity of the shared low-rank projection alone does not increase proprioception's contribution.
Together, these results point to a structural limitation in how existing adapters accommodate multiple modalities within a shared projection, motivating a design that explicitly accounts for differences in modality dimensionality and scale.

\section{Method}
\label{sec:method}

To address this limitation, we propose \ours, a proprioception-aware low-rank adaptation method for VLA policies.
\ours makes adapter updates more responsive to the robot state while letting each modality's contribution vary with the current context and the flow timestep.

\paragraph{Overview.} 
\ours adapts the multimodal conditioning projection of a pretrained VLA policy. It compresses and normalizes each modality separately, adaptively weights the resulting features, and fuses them into an update to the frozen projection (\Cref{fig:framework}).

Let $x = [x_\ell; x_p; x_v]$ denote the concatenated language, proprioceptive, and visual features, where $x_m\in\mathbb{R}^{d_m}$ and $d_{\mathrm{in}} = \sum_m d_m$. For a pretrained projection $W_0 \in\mathbb{R}^{d_{\mathrm{out}}\times d_{\mathrm{in}}}$, \ours computes
\begin{equation}
    y = W_0x +\Delta h(x,t),
\end{equation}
where $W_0$ remains frozen, $t$ is the flow timestep, and $\Delta h$ is the learned adapter output. 

\paragraph{Modality-Specific Compression.} Each modality has its own learned projection $A_m$ that maps its input features to a compressed representation $u_m \in \mathbb{R}^r$:
\begin{equation}
    u_m = A_m x_m, \quad
    A_m \in \mathbb{R}^{r \times d_m}, \quad
    m \in \{\ell, p, v\}.
\label{eq:modality_compression}
\end{equation}
These projections learn which features to retain from each modality before fusion. Because all modalities share the same compression dimension $r$, each is represented by an equally sized vector at the fusion stage, regardless of its original input dimensionality.

\paragraph{Modality Normalization.} Equal dimensionality, however, does not guarantee comparable feature magnitudes. We therefore apply parameter-free RMS normalization~\cite{zhang2019root} to each compressed modality representation independently:
\begin{equation}
    z_m = \frac{u_m}
    {\sqrt{\frac{1}{r}\lVert u_m \rVert_2^2 + \epsilon}},
    \label{eq:modality_normalization}
\end{equation}
where $\epsilon = 10^{-6}$ is a small constant for numerical stability. This normalization places the modality features on a comparable scale before reweighting, reducing the direct influence of magnitude differences on fusion.

\paragraph{Adaptive Modality Weighting.} A gating network predicts modality weights and a shared scalar gain from the flow timestep and per-modality magnitude summaries. The timestep allows the weights to change over the course of action generation, while the magnitude summaries provide information about the current context. The gate input $q$ is defined as
\begin{equation}
    \begin{aligned}
        q &= [\phi(t); s_\ell; s_p; s_v], \\
        s_m &= \log\max(\lVert u_m \rVert_2, \epsilon),
    \end{aligned}
    \label{eq:gate_input}
\end{equation}
where $\phi(t)$ is a fixed Fourier embedding of the timestep. We compute the magnitude summaries $s_m$ before normalization so that the gate can learn how feature scales should influence the weighting, rather than letting the scales directly determine the fused representation.

Three per-modality networks $f_m$ predict modality scores, and a fourth, $f_g$, predicts a shared positive gain:
\begin{equation}
    \begin{aligned}
        \pi_m(q) &=
        \frac{\exp(f_m(q))}
        {\sum_{j \in \{\ell,p,v\}} \exp(f_j(q))}, \\
        \gamma(q) &= \operatorname{softplus}(f_g(q)).
    \end{aligned}
    \label{eq:modality_gating}
\end{equation}
Each network is a two-layer MLP with SiLU activation. The softmax weights $\pi_m$ determine the relative allocation across modalities, while $\gamma$ controls the overall scale:
\begin{equation}
    \widetilde{z}_m = 3\,\gamma(q)\, \pi_m(q)\,z_m.
    \label{eq:weighted_modalities}
\end{equation}
The factor of three ensures $3\pi_m = 1$ under uniform allocation ($\pi_m = 1/3$), so the weights rescale each modality relative to this default. Together, $\pi_m$ and $\gamma$ decouple the choice of which modalities to emphasize from the strength of their combined contribution. 

\paragraph{Fusion and Output Projection.} We concatenate the weighted features, fuse them into an $r_f$-dimensional space, and project it to the pretrained layer's output dimension:
\begin{equation}
    h_f = F[\widetilde{z}_\ell;\widetilde{z}_p;\widetilde{z}_v], \quad
    \Delta h(x,t) = \frac{\alpha}{r_f} B h_f,
    \label{eq:fusion_output}
\end{equation}
where $F \in \mathbb{R}^{r_f \times 3r}$ and $B \in \mathbb{R}^{d_{\mathrm{out}} \times r_f}$ are trainable matrices, and $\alpha$ is a scaling factor. Decoupling compression from fusion allows the fusion rank $r_f$ to be increased while keeping $r$ fixed. Each additional fusion rank introduces $3r + d_{\mathrm{out}}$ parameters, compared with $d_{\mathrm{in}} + d_{\mathrm{out}}$ for an additional LoRA rank. In our main configuration, each increment of $r_f$ therefore requires approximately $5.75\times$ fewer parameters than an increment of the LoRA rank.
\section{Experiments}
\begin{table*}[t]
\centering
\caption{
\textbf{Task success and inference efficiency in simulation under two adaptation budgets.}
Comparison of \ours{} with existing parameter-efficient fine-tuning methods across three LIBERO suites at comparable trainable-parameter budgets: the main budget ($\approx$28K parameters, top) and an increased budget ($\approx$43K parameters, bottom).
Success rates (\%) are reported as mean $\pm$ standard deviation over five seeds.
Wins counts task-level best results across 30 tasks within each budget, including ties.
Params denotes trainable parameters, and throughput is measured in action chunks and actions per second. For all the efficiency measures, we compute the conditioning projection once and cache it for the remaining timesteps. 
Best results within each budget are highlighted in bold; second-best underlined. 
}
\label{tab:main_mid}
\label{tab:main_large} %

\footnotesize
\setlength{\tabcolsep}{3pt}
\renewcommand{\arraystretch}{1.1}

\providecommand{\accval}[2]{\mbox{$#1 \pm #2$}}

\begin{tabularx}{\textwidth}{
  @{}
  >{\raggedright\arraybackslash}p{56pt}
  l |
  *{4}{>{\centering\arraybackslash}X} |
  >{\centering\arraybackslash}p{30pt} |
  c c c
  @{}
}
\toprule

\multirow{2}{*}{\textbf{Method}}
& \multirow{2}{*}{\textbf{Venue}}
& \multicolumn{4}{c|}{\textbf{Success rate (\%)}}
& \multirow{2}{*}{\textbf{Wins}}
& \multicolumn{3}{c}{\textbf{Efficiency}} \\

\cmidrule(lr){3-6}
\cmidrule(l){8-10}

&
& \textbf{Spatial}
& \textbf{Goal}
& \textbf{Long}
& \textbf{Avg.}
&
& \textbf{Params}
& \textbf{Chunks/s}
& \textbf{Actions/s} \\
\midrule
\multicolumn{10}{c}{\textit{Main adaptation configuration}} \\
\midrule

LoRA~\cite{hu2022lora}
& ICLR'22
& \accval{60.8}{2.3}
& \accval{\underline{73.7}}{1.7}
& \accval{37.0}{1.6}
& \accval{57.2}{1.5}
& 3/30
& 27,792
& 2.20
& 17.56\\

AdaLoRA~\cite{zhang2023adaptive}
& ICLR'23
& \accval{44.2}{2.4}
& \accval{59.6}{1.1}
& \accval{27.2}{2.0}
& \accval{43.7}{1.4}
& 0/30
& 27,801
& 2.18
& 17.47 \\

SHiRA \cite{bhardwaj2024sparse}
& NeurIPS'24
& \accval{61.8}{2.9}
& \accval{72.8}{1.1}
& \accval{40.9}{1.3}
& \accval{58.5}{1.1}
& 4/30
& 27,792
& 2.15
& 17.23 \\

DeLoRA~\cite{bini2025decoupling}
& ICLR'25
& \accval{41.1}{2.0}
& \accval{58.8}{1.3}
& \accval{24.8}{2.5}
& \accval{41.6}{1.2}
& 0/30
& 27,793
& 2.17
& 17.44 \\

GraLoRA~\cite{jung2025gralora}
& NeurIPS'25
& \accval{59.2}{1.7}
& \accval{69.8}{2.9}
& \accval{33.2}{1.1}
& \accval{54.0}{0.9}
& 1/30
& 24,704
& 2.16
& 17.33 \\

HiRA~\cite{ICLR2025_48c368f1}
& ICLR'25
& \accval{56.1}{1.0}
& \accval{60.6}{1.1}
& \accval{31.8}{1.6}
& \accval{49.5}{0.4}
& 0/30
& 27,792
& \underline{2.22}
& \underline{17.79} \\

RandLoRA~\cite{albert2025randlora}
& ICLR'25
& \accval{59.2}{1.1}
& \accval{71.9}{1.1}
& \accval{41.2}{1.6}
& \accval{57.5}{0.9}
& 2/30
& 27,144
& 2.18
& 17.48 \\

MokA$^{\dagger}$~\cite{NEURIPS2025_c8d606e3}
& NeurIPS'25
& \accval{63.6}{1.3}
& \accval{71.8}{1.4}
& \accval{40.7}{1.6}
& \accval{58.7}{0.9}
& 2/30
& 27,792
& 2.18
& 17.56 \\

ABBA~\cite{singhal2026abba}
& ICLR'26
& \accval{\underline{67.2}}{2.8}
& \accval{70.6}{2.6}
& \accval{\underline{42.3}}{1.4}
& \accval{\underline{60.0}}{1.3}
& \underline{5/30}
& 30,880
& \textbf{2.25}
& \textbf{18.04} \\

\addlinespace[2pt]
\multicolumn{1}{@{}>{\columncolor[gray]{0.95}[0pt][\tabcolsep]}l}{\ours}
& \oursbg ---
& \oursbg \accval{\mathbf{69.1}}{1.5}
& \oursbg \accval{\mathbf{75.4}}{0.7}
& \oursbg \accval{\mathbf{43.8}}{0.9}
& \oursbg \accval{\mathbf{62.8}}{0.3}
& \oursbg \textbf{14/30}
& \oursbg 28,400
& \oursbg 2.17
& \multicolumn{1}{>{\columncolor[gray]{0.95}[\tabcolsep][0pt]}c@{}}{17.39} \\

\midrule[\heavyrulewidth]
\multicolumn{10}{c}{\textit{Increased adaptation budget}} \\
\midrule

LoRA~\cite{hu2022lora}
& ICLR'22
& \accval{68.9}{2.1}
& \accval{74.8}{0.7}
& \accval{43.4}{1.9}
& \accval{62.4}{0.8}
& 2/30
& 43,232
& 2.17
& 17.43 \\

AdaLoRA~\cite{zhang2023adaptive}
& ICLR'23
& \accval{51.8}{2.7}
& \accval{67.4}{2.6}
& \accval{34.0}{1.1}
& \accval{51.1}{1.4}
& 0/30
& 43,246
& 2.20
& 17.59 \\

SHiRA~\cite{bhardwaj2024sparse}
& NeurIPS'24
& \accval{66.6}{0.8}
& \accval{\underline{79.6}}{1.6}
& \accval{44.9}{1.8}
& \accval{63.7}{0.7}
& \underline{6/30}
& 43,232
& 2.15
& 17.22 \\

DeLoRA~\cite{bini2025decoupling}
& ICLR'25
& \accval{41.9}{1.4}
& \accval{54.9}{1.4}
& \accval{26.1}{1.3}
& \accval{41.0}{0.9}
& 0/30
& 43,233
& 2.18
& 17.45 \\

GraLoRA~\cite{jung2025gralora}
& NeurIPS'25
& \accval{70.8}{1.9}
& \accval{\mathbf{80.2}}{0.6}
& \accval{44.1}{1.9}
& \accval{\underline{65.1}}{1.1}
& 2/30
& 43,232
& 2.16
& 17.33 \\

HiRA~\cite{ICLR2025_48c368f1}
& ICLR'25
& \accval{63.0}{3.0}
& \accval{62.2}{1.7}
& \accval{31.7}{1.3}
& \accval{52.3}{1.5}
& 0/30
& 43,232
& \underline{2.20}
& \underline{17.62} \\

RandLoRA~\cite{albert2025randlora}
& ICLR'25
& \accval{67.6}{1.7}
& \accval{76.1}{1.5}
& \accval{\mathbf{49.4}}{2.6}
& \accval{64.4}{0.8}
& 1/30
& 44,548
& 2.17
& 17.41 \\

MokA$^{\dagger}$~\cite{NEURIPS2025_c8d606e3}
& NeurIPS'25
& \accval{\underline{72.8}}{1.0}
& \accval{75.5}{0.9}
& \accval{45.8}{1.3}
& \accval{64.7}{0.7}
& 5/30
& 41,668
& 2.19
& 17.57 \\

ABBA~\cite{singhal2026abba}
& ICLR'26
& \accval{66.7}{1.1}
& \accval{78.0}{1.7}
& \accval{45.9}{1.7}
& \accval{63.5}{0.6}
& 5/30
& 43,232
& \textbf{2.24}
& \textbf{17.99} \\

\addlinespace[2pt]
\multicolumn{1}{@{}>{\columncolor[gray]{0.95}[0pt][\tabcolsep]}l}{\ours}
& \oursbg ---
& \oursbg \accval{\mathbf{75.2}}{1.9}
& \oursbg \accval{\underline{79.6}}{2.1}
& \oursbg \accval{\underline{48.2}}{1.0}
& \oursbg \accval{\mathbf{67.7}}{0.8}
& \oursbg \textbf{12/30}
& \oursbg 43,240
& \oursbg 2.17
& \multicolumn{1}{>{\columncolor[gray]{0.95}[\tabcolsep][0pt]}c@{}}{17.37} \\
\bottomrule
\end{tabularx}

\vspace{2pt}
\begin{minipage}{\textwidth}
\scriptsize
$^{\dagger}$In our experiments, MokA achieves a very low success rate. We instead report the baseline introduced in their work, ``Uni LoRA + MM LoRA''.
\end{minipage}
\end{table*}

We evaluate \ours to answer three questions: 
(i) Does it improve task success over existing adapters under matched training and evaluation protocols? 
(ii) How does each component contribute? 
(iii) Are its gains associated with more effective use of proprioception during adaptation?

\subsection{Experimental Setup}

For simulation experiments, we use the DiT-flow policy from CLARE~\cite{romer2026clare}, pretrained on LIBERO-90. The policy encodes images with a DINOv2 ViT-B/14 encoder~\cite{oquab2024dinov} and language instructions with a CLIP text encoder~\cite{radford2021learning}. Proprioceptive features are directly concatenated with the vision and language features. An AdaLN-based Diffusion Transformer~\cite{peebles2023scalable} generates actions through conditional flow matching, conditioned on all three modalities. We freeze all pretrained weights and apply adapters to the shared global conditioning projection.

We evaluate on three LIBERO~\cite{liu2023libero} suites (Spatial, Goal, and Long), each consisting of ten tasks. All methods start from the same LIBERO-90 base checkpoint. For each method and suite, we train a single adapter using demonstrations from all ten tasks. We use the same training protocol for all methods and choose method-specific ranks to obtain comparable trainable parameter counts. We then evaluate each task with 50 episodes per seed over five evaluation seeds, yielding 2,500 rollouts per method and suite. 

To assess robustness to changes in deployment conditions, we also evaluate on LIBERO-Plus~\cite{Fei_2026_CVPR} using the same three suites. This benchmark introduces seven types of perturbations: lighting conditions, background textures, initial robot position, object layouts, sensor noise, camera viewpoints, and language instructions. We reuse the corresponding LIBERO adapter checkpoints without additional fine-tuning and follow the standard LIBERO-Plus protocol using a single seed. Full implementation details are provided in the supplementary materials.

\subsection{Main Results}

\paragraph{Main Comparison.} Under the main adaptation configuration (Table~\ref{tab:main_mid}, top), \ours achieves the highest average success rate of 62.8\% with 28.4K trainable parameters, outperforming LoRA by 5.6\%p and the strongest baseline, ABBA, by 2.8\%p. Its advantage extends across all three suites, with the largest gains over LoRA on Spatial (+8.3\%p) and Long (+6.8\%p). At the task level, our method is best on 14 of the 30 tasks, followed by ABBA and SHiRA with five and four wins, respectively. These gains come with little inference overhead: \ours runs at 2.17 action chunks/s versus 2.25 for the fastest baseline.

\begin{table}[!t]
\centering
\caption{
\textbf{Robustness under different perturbations.}
We compare adaptation methods across perturbation types on LIBERO-Plus. Gra., Rand. and Avg. refer to GraLoRA, RandLoRA, and average, respectively. Best results per category are highlighted in bold; second-best are underlined. 
}
\label{tab:libero-plus}

\footnotesize
\setlength{\tabcolsep}{1pt}
\renewcommand{\arraystretch}{1.15}
\setlength{\aboverulesep}{2pt}
\setlength{\belowrulesep}{2pt}

\begin{tabularx}{\columnwidth}{
  @{}
  l<{\hspace{2pt}} |
  *{5}{>{\centering\arraybackslash}X} |
  >{\centering\arraybackslash}X
  @{}
}
\toprule
\textbf{Perturbation}
& \textbf{LoRA}
& \textbf{Gra.}
& \textbf{Rand.}
& \textbf{MokA}
& \textbf{ABBA}
& \textbf{\ours} \\
\midrule

Lighting
& 28.6 & 34.8 & 32.7 & 34.6 & \textbf{46.4} & \underline{45.3} \\

Background
& 18.0 & 16.4 & 13.8 & 17.8 & \textbf{19.6} & \underline{19.4} \\

Robot init.
& \underline{30.9} & 27.8 & 24.3 & 28.3 & \underline{30.9} & \textbf{32.2} \\

Object layout
& 28.4 & 31.5 & 29.7 & 34.0 & \textbf{37.0} & \underline{35.3} \\

Sensor noise
& \textbf{10.0} & \underline{9.7} & 4.7 & 8.6 & 8.7 & 9.3 \\

Camera
& \underline{10.2} & 5.8 & 5.5 & 8.9 & \textbf{10.6} & \underline{10.2} \\

Language
& 9.6 & 9.0 & \underline{10.9} & 10.0 & 9.1 & \textbf{13.7} \\

\midrule
\rowcolor[gray]{0.95}
\textbf{Avg.}
& 19.4 & 19.3 & 17.4 & 20.3 & \underline{23.2} & \textbf{23.6} \\

\bottomrule
\end{tabularx}
\end{table}

\paragraph{Effect of Adaptation Budget.} With a larger adaptation budget, \ours reaches an average success rate of 67.7\%, outperforming LoRA by 5.3\%p and the strongest baseline by 2.6\%p (Table~\ref{tab:main_large}, bottom). Notably, it ranks first under both budgets, whereas the rankings of the baselines change considerably. For example, ABBA drops from second to sixth, while GraLoRA rises from seventh to second. This indicates that the advantage of our method persists as adaptation capacity increases. Because the policy contains only a single adapter, we observe no noticeable change in policy throughput across adapter capacities. Our method achieves a 62.8\% average success rate with 28.4K trainable parameters (Table~\ref{tab:main_mid}, top), outperforming several baselines at the larger budget. It is only 2.3\%p behind the strongest baseline while using 34\% fewer parameters, showing its efficiency.

\paragraph{Robustness to Varying Deployment Conditions.} We evaluate robustness on LIBERO-Plus, which introduces seven types of perturbations at evaluation time. We reuse the checkpoints trained on the standard LIBERO suites without further fine-tuning, testing whether their learned corrections remain effective under challenging conditions. As shown in Table~\ref{tab:libero-plus}, \ours achieves the highest average success rate of 23.6\%, exceeding LoRA by 4.2\%p and ABBA by 0.4\%p. Our method performs best under changes to the robot's initial configuration and language instructions while remaining close to the best method in other evaluated perturbations. Its advantage under changes to the robot's initial configuration is consistent with our more effective use of proprioception during adaptation. Notably, RandLoRA, one of the strongest baselines in our main experiments (Table~\ref{tab:main_mid}), achieves the lowest average success rate under these perturbations at 17.4\%, which is 6.2\%p below that of our method.
This highlights the importance of consistent performance under varied deployment conditions and supports the robustness of our approach over existing adapters.

\begin{figure}[t]
    \centering

    \begin{subfigure}[t]{0.49\linewidth}
        \centering
        \includegraphics[height=1.34\linewidth]
            {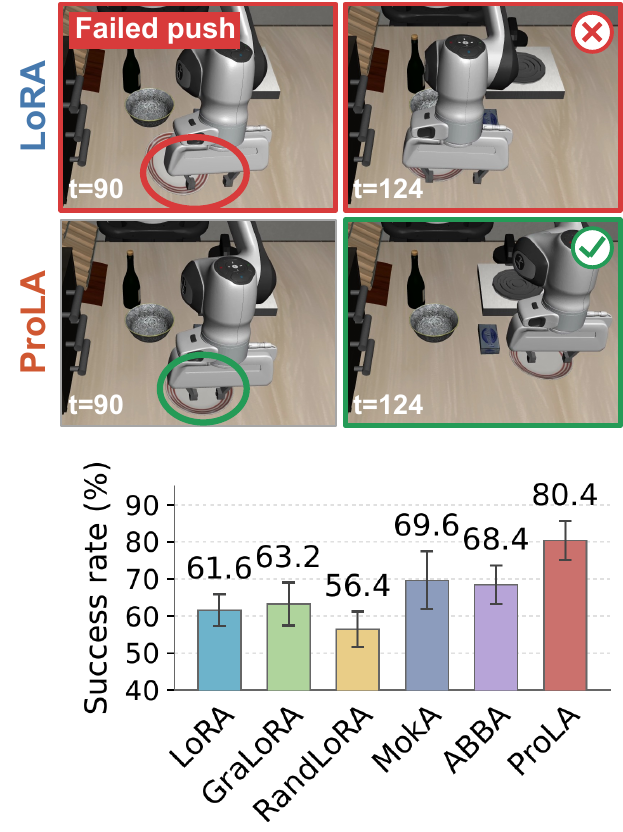}
        \caption{Pushing}
        \label{fig:qualitative_pushing}
    \end{subfigure}
    \hfill
    \begin{subfigure}[t]{0.49\linewidth}
        \centering
        \includegraphics[height=1.34\linewidth]
            {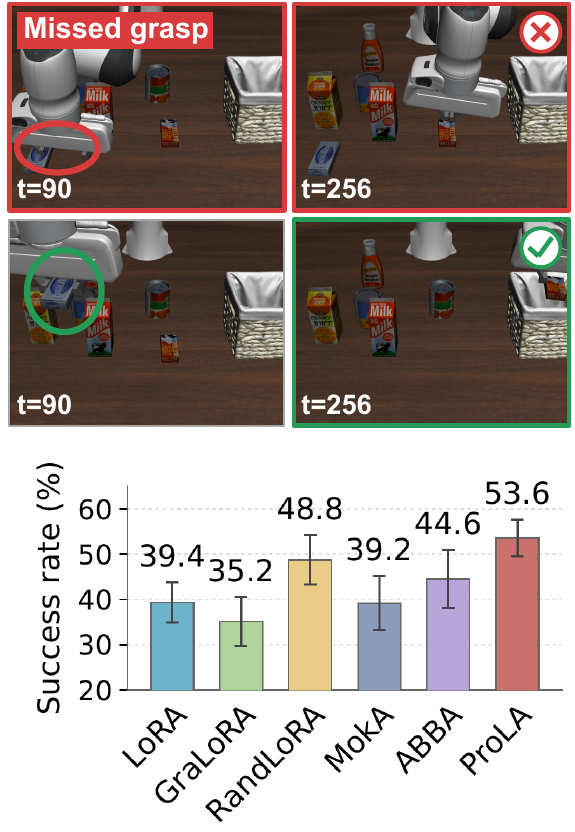}
        \caption{Small object manipulation}
        \label{fig:qualitative_small_objects}
    \end{subfigure}

    \caption{
        \textbf{Qualitative and quantitative comparisons on state-critical tasks.} 
        (a) Pushing requires maintaining contact with the object throughout the trajectory.
        (b) Grasping small, flat objects requires precise positioning.
        By making effective use of proprioceptive features, \ours clearly outperforms the baselines.
    }
    \label{fig:qualitative_comparison}
\end{figure}

\subsection{In-Depth Analyses}

\paragraph{State-Critical Tasks.} We examine whether \ours yields larger gains on tasks that require precise positioning and contact. We select these state-critical tasks with a simple criterion: tasks that require grasping small, flat objects, which demands accurate positioning, and tasks that require pushing, which demands sustained contact along a trajectory. In Figure~\ref{fig:qualitative_comparison}, our method outperforms ABBA, the strongest baseline, by 12\%p and 9\%p on these two task categories, demonstrating its advantage on state-critical tasks.

\begin{table}[!t]
\centering
\caption{
\textbf{Component ablation of \ours on LIBERO.}
Norm. and Gate denote modality-wise RMS normalization and adaptive gating.
\ours variants retain modality-specific compression and linear fusion.
Success rates are reported in \%.
}
\label{tab:component_ablation}

\footnotesize
\setlength{\tabcolsep}{1pt}
\renewcommand{\arraystretch}{1.15}
\setlength{\aboverulesep}{2pt}
\setlength{\belowrulesep}{2pt}

\begin{tabularx}{\columnwidth}{
  @{}
  >{\columncolor{white}[0pt][\tabcolsep]}l<{\hspace{2pt}} |
  >{\hspace{2pt}}c<{\hspace{2pt}} |
  *{3}{>{\centering\arraybackslash}X} |
  >{\columncolor{white}[\tabcolsep][0pt]
    \centering\arraybackslash}X
  @{}
}
\toprule
\textbf{Method}
& \textbf{Parameter}
& \textbf{Spatial}
& \textbf{Goal}
& \textbf{Long}
& \textbf{Avg.} \\
\midrule

LoRA ($r=9$)
& 27,792
& 60.8 & 73.7 & 37.0 & 57.2 \\

\hspace{0.6em}+ Norm.
& 27,792
& 59.6 & 70.2 & 37.3 & 55.7 \\

\hspace{0.6em}+ Prop. scaling {\scriptsize ($\times10$)}
& 27,792
& 63.0 & 74.8 & 37.6 & 58.5 \\

\hspace{0.6em}+ Prop. scaling {\scriptsize ($\times100$)}
& 27,792
& 64.9 & 68.4 & 39.5 & 57.6 \\

\midrule

\ours (base)
& 27,919
& 63.2 & 68.4 & 38.5 & 56.7 \\

\hspace{0.6em}+ Norm.
& 27,919
& 66.3 & 68.4 & 42.4 & 59.0 \\

\hspace{0.6em}+ Gate
& 28,400
& 62.4 & 73.4 & 40.0 & 58.6 \\

\rowcolor[gray]{0.95}
\hspace{0.6em}+ Norm. + Gate
& 28,400
& \textbf{69.1}
& \textbf{75.4}
& \textbf{43.8}
& \textbf{62.8} \\

\bottomrule
\end{tabularx}
\end{table}

\paragraph{Component Ablation.} Table~\ref{tab:component_ablation} examines whether simple changes to LoRA's inputs improve adaptation and how normalization and gating contribute to \ours. For LoRA, we test modality-wise input normalization and scaling of the proprioceptive features by factors of 10 and 100.

Normalizing LoRA's inputs reduces the average success rate from 57.2\% to 55.7\%. Scaling proprioception yields only modest gains, reaching 58.5\% at $\times$10 and 57.6\% at $\times$100. Upscaling improves Spatial and Long but degrades Goal. These results suggest that simply amplifying proprioception is insufficient to realize its benefits. 

Modality-specific compression and linear fusion alone achieve 56.7\%, compared with 57.2\% for LoRA. Separating modalities is therefore insufficient for effective adaptation. In our method, normalization increases the average success rate from 56.7\% to 59.0\%, with improvements on Spatial (+3.1\%p) and Long (+3.9\%p). This contrast shows that the benefit of normalization depends on where and how it is applied. The gating network alone raises the success rate to 58.6\%, with a large improvement on Goal (+5\%p). Combining both components yields the full \ours, which achieves 62.8\% on average and the highest success rate on every suite. The gating network thus benefits from feature normalization, reflecting their complementary roles: normalization makes the compressed modalities comparable in scale, while gating adjusts their relative contributions during action generation. 

\begin{figure}[t]
    \centering
    \includegraphics[width=0.95\linewidth]{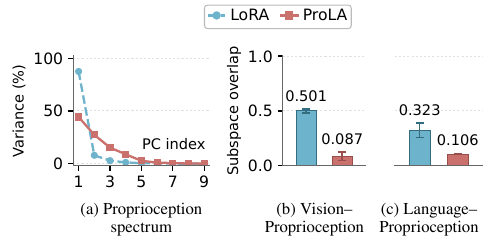}
    \caption{
        \textbf{Proprioceptive variation and cross-modal overlap.} (a) \ours spreads adapter output variance more evenly across principal components than LoRA. (b,c) \ours shows lower state–vision and state–text overlap between the top-three principal subspaces of each modality (0 for orthogonal, 1 for identical). Results are averaged over LIBERO-Spatial, Goal, and Long; error bars show one standard deviation across suites.
    }
    \label{fig:svd_analysis}
\end{figure}

\paragraph{Proprioceptive Subspace Analysis.} We next examine the structure of proprioceptive adaptation beyond the magnitude of its contribution. Using singular value decomposition (SVD), we identify the principal directions along which the outputs vary and measure the variance fraction captured by each direction. We analyze the centered modality-specific outputs for 2,000 matched observations per suite and average the results over the three suites. We report the explained variance in \%, which allows us to compare distributions independently of the overall output magnitude.

In Figure~\ref{fig:svd_analysis}(a), LoRA's proprioceptive variation concentrates along a single direction: its first component alone explains 87.4\% of the variance versus 44.2\% for \ours. The next three components account for a further 51.4\% under our method but only 11.9\% under LoRA. 
Thus, \ours's proprioceptive adaptation spans a broader range of output directions, enabling more diverse correction patterns.

We also measure the vision--proprioception and language--proprioception subspace overlap using the three leading principal components of each modality (Figure~\ref{fig:svd_analysis}(b,c)). The lower overlap under our approach indicates that its dominant proprioceptive variations are less aligned with those of the vision and language modalities. Together, the broader variance distribution and lower cross-modal overlap suggest greater flexibility in how proprioceptive contributions modify the policy's conditioning features. %

\begin{figure}
    \centering
    \includegraphics[width=\linewidth]{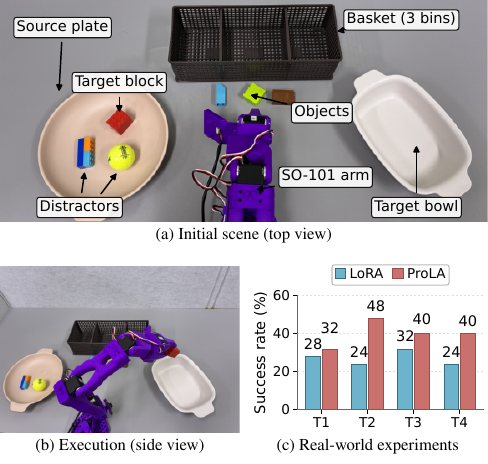}
    \caption{\textbf{Real-world experiments using an SO-101 robot.} (a) Representative setup for picking the red block from a plate containing distractors and placing it in the target bowl. (b) Side view of a rollout by \ours. (c) Success rates over 25 trials per task and method; \ours outperforms LoRA on all four tasks.}
    \label{fig:real-world}
\end{figure}

\subsection{Real-World Experiments}
We compare \ours and LoRA on four pick-and-place tasks using an SO-101 robot. Each task requires the robot to grasp a small red block from a source plate containing several distractors and place it at a designated destination, either one of three basket bins or a separate bowl. We collect 975 trajectories spanning 10 tasks (425,753 observation-action samples) and pretrain the VLA policy on them. Both methods start from the same pretrained checkpoint and use the same 300 fine-tuning demonstrations (154,366 observation-action samples in total). The policy receives a language instruction, three camera views (top, front, and gripper), and the gripper's position, orientation, and opening state. For both methods, we apply the respective adapter to the multimodal conditioning projection and additionally insert LoRA adapters into the attention and FFN blocks of the DiT action head. We evaluate each method over 25 trials per task, with a one-minute limit per trial. The target block and distractor positions vary across trials, and both methods are evaluated under the same conditions.

As shown in Figure~\ref{fig:real-world}, \ours achieves an average success rate of 40\%, compared with 27\% for LoRA, a gain of 13\%p. The improvements extend across all tasks, with the largest gains on Tasks 2 and 4 (+24\%p and +16\%p). Qualitative rollout inspection shows that these gains arise mainly in the grasping and placement stages. Our method more often grasps the small target block successfully and makes fewer errors when delivering it to the designated area. LoRA, in particular, struggles to grasp the small block, which requires precise positioning. These results show that the gains observed in simulation carry over to physical manipulation. Together with the simulation ablations, they underscore the importance of using proprioception effectively for tasks that require precise grasping.

\section{Conclusion}
\label{sec:conclusion}

We revisited low-rank adaptation of VLA policies by examining how effectively adapters use proprioception.
Our analysis shows that access to proprioception does not guarantee its effective use by the evaluated adapters and points to limitations in how their structure accommodates differences in modality dimensionality and scale.
Motivated by these findings, \ours compresses each modality separately, normalizes the resulting features to comparable scales, and adaptively weights their contributions at each flow timestep.
Our approach achieves the best average success rate on LIBERO among nine parameter-efficient baselines, mainly through more effective use of proprioception, and improves performance on all four real-world tasks.
These results highlight that effective adaptation depends not only on adapter capacity but also on how adapters accommodate different modalities.
Our analysis also provides a practical way to examine whether access to a modality translates into a meaningful contribution to adaptation.
Our study is limited to a single policy architecture and four real-world tasks.
Future work includes extending this approach to policies that represent proprioception as a separate token, as well as to other compact inputs such as force and touch.
Another direction is to develop designs that retain these benefits while allowing the adapter to be merged into the base policy.

{
    \small
    \bibliographystyle{ieeenat_fullname}
    \bibliography{main}

@String(CVPR= {IEEE Conf. Comput. Vis. Pattern Recog.})

@String(ICCV= {Int. Conf. Comput. Vis.})

@String(NIPS= {Adv. Neural Inform. Process. Syst.})

@String(ICML = {Int. Conf. Machine Learn.})

@String(ICLR = {Int. Conf. Learn. Represent.})

@String(AAAI = {AAAI})

@String(CVPR  = {CVPR})

@String(ICCV  = {ICCV})

@String(NIPS  = {NeurIPS})

@String(ICLR  = {ICLR})

@String(ICML  = {ICML})

@String(CORL  = {CoRL})

@String(RSS   = {RSS})

@String(ICRA  = {ICRA})

@String(EACL  = {EACL})

@String(ICANN = {ICANN})

@String(RAL   = {IEEE RA-L})

@String(TMLR  = {TMLR})

@String(COLING = {Proc. Int. Conf. Comput. Linguist.})

@inproceedings{black2024pi0,
  title     = {$\pi_0$: A Vision-Language-Action Flow Model for
               General Robot Control},
  author    = {Black, Kevin and Brown, Noah and Driess, Danny
               and Esmail, Adnan and Equi, Michael Robert
               and Finn, Chelsea and Fusai, Niccolo
               and Groom, Lachy and Hausman, Karol
               and Ichter, Brian and Jakubczak, Szymon
               and Jones, Tim and Ke, Liyiming
               and Levine, Sergey and Li-Bell, Adrian
               and Mothukuri, Mohith and Nair, Suraj
               and Pertsch, Karl and Shi, Lucy Xiaoyang
               and Smith, Laura and Tanner, James
               and Vuong, Quan and Walling, Anna
               and Wang, Haohuan and Zhilinsky, Ury},
  booktitle = RSS,
  year      = {2025}
}

@inproceedings{pmlr-v305-black25a,
  title     = {$\pi_{0.5}$: A Vision-Language-Action Model with
               Open-World Generalization},
  author    = {Black, Kevin and Brown, Noah and Darpinian, James
               and Dhabalia, Karan and Driess, Danny
               and Esmail, Adnan and Equi, Michael Robert
               and Finn, Chelsea and Fusai, Niccolo
               and Galliker, Manuel Y. and Ghosh, Dibya
               and Groom, Lachy and Hausman, Karol
               and Ichter, Brian and Jakubczak, Szymon
               and Jones, Tim and Ke, Liyiming
               and LeBlanc, Devin and Levine, Sergey
               and Li-Bell, Adrian and Mothukuri, Mohith
               and Nair, Suraj and Pertsch, Karl
               and Ren, Allen Z. and Shi, Lucy Xiaoyang
               and Smith, Laura and Springenberg, Jost Tobias
               and Stachowicz, Kyle and Tanner, James
               and Vuong, Quan and Walke, Homer
               and Walling, Anna and Wang, Haohuan
               and Yu, Lili and Zhilinsky, Ury},
  booktitle = CORL,
  pages     = {17--40},
  year      = {2025}
}

@inproceedings{kim2025fine,
  title     = {Fine-Tuning Vision-Language-Action Models:
               Optimizing Speed and Success},
  author    = {Kim, Moo Jin and Finn, Chelsea and Liang, Percy},
  booktitle = RSS,
  year      = {2025}
}

@inproceedings{chi2023diffusion, 
    author    = {Cheng Chi AND Siyuan Feng AND Yilun Du AND Zhenjia Xu AND Eric Cousineau AND Benjamin CM Burchfiel AND Shuran Song}, 
    title     = {{Diffusion Policy: Visuomotor Policy Learning via Action Diffusion}}, 
    booktitle = RSS, 
    year      = {2023}, 
    doi       = {10.15607/RSS.2023.XIX.026} 
}

@inproceedings{open_x_embodiment_rt_x_2023,
  author={O’Neill, Abby and Rehman, Abdul and Maddukuri, Abhiram and Gupta, Abhishek and Padalkar, Abhishek and Lee, Abraham and Pooley, Acorn and Gupta, Agrim and Mandlekar, Ajay and Jain, Ajinkya and Tung, Albert and Bewley, Alex and Herzog, Alex and Irpan, Alex and Khazatsky, Alexander and Rai, Anant and Gupta, Anchit and Wang, Andrew and Singh, Anikait and Garg, Animesh and Kembhavi, Aniruddha and Xie, Annie and Brohan, Anthony and Raffin, Antonin and Sharma, Archit and Yavary, Arefeh and Jain, Arhan and Balakrishna, Ashwin and Wahid, Ayzaan and Burgess-Limerick, Ben and Kim, Beomjoon and Schölkopf, Bernhard and Wulfe, Blake and Ichter, Brian and Lu, Cewu and Xu, Charles and Le, Charlotte and Finn, Chelsea and Wang, Chen and Xu, Chenfeng and Chi, Cheng and Huang, Chenguang and Chan, Christine and Agia, Christopher and Pan, Chuer and Fu, Chuyuan and Devin, Coline and Xu, Danfei and Morton, Daniel and Driess, Danny and Chen, Daphne and Pathak, Deepak and Shah, Dhruv and Büchler, Dieter and Jayaraman, Dinesh and Kalashnikov, Dmitry and Sadigh, Dorsa and Johns, Edward and Foster, Ethan and Liu, Fangchen and Ceola, Federico and Xia, Fei and Zhao, Feiyu and Stulp, Freek and Zhou, Gaoyue and Sukhatme, Gaurav S. and Salhotra, Gautam and Yan, Ge and Feng, Gilbert and Schiavi, Giulio and Berseth, Glen and Kahn, Gregory and Wang, Guanzhi and Su, Hao and Fang, Hao-Shu and Shi, Haochen and Bao, Henghui and Ben Amor, Heni and Christensen, Henrik I and Furuta, Hiroki and Walke, Homer and Fang, Hongjie and Ha, Huy and Mordatch, Igor and Radosavovic, Ilija and Leal, Isabel and Liang, Jacky and Abou-Chakra, Jad and Kim, Jaehyung and Drake, Jaimyn and Peters, Jan and Schneider, Jan and Hsu, Jasmine and Bohg, Jeannette and Bingham, Jeffrey and Wu, Jeffrey and Gao, Jensen and Hu, Jiaheng and Wu, Jiajun and Wu, Jialin and Sun, Jiankai and Luo, Jianlan and Gu, Jiayuan and Tan, Jie and Oh, Jihoon and Wu, Jimmy and Lu, Jingpei and Yang, Jingyun and Malik, Jitendra and Silvério, João and Hejna, Joey and Booher, Jonathan and Tompson, Jonathan and Yang, Jonathan and Salvador, Jordi and Lim, Joseph J. and Han, Junhyek and Wang, Kaiyuan and Rao, Kanishka and Pertsch, Karl and Hausman, Karol and Go, Keegan and Gopalakrishnan, Keerthana and Goldberg, Ken and Byrne, Kendra and Oslund, Kenneth and Kawaharazuka, Kento and Black, Kevin and Lin, Kevin and Zhang, Kevin and Ehsani, Kiana and Lekkala, Kiran and Ellis, Kirsty and Rana, Krishan and Srinivasan, Krishnan and Fang, Kuan and Singh, Kunal Pratap and Zeng, Kuo-Hao and Hatch, Kyle and Hsu, Kyle and Itti, Laurent and Chen, Lawrence Yunliang and Pinto, Lerrel and Fei-Fei, Li and Tan, Liam and Fan, Linxi Jim and Ott, Lionel and Lee, Lisa and Weihs, Luca and Chen, Magnum and Lepert, Marion and Memmel, Marius and Tomizuka, Masayoshi and Itkina, Masha and Castro, Mateo Guaman and Spero, Max and Du, Maximilian and Ahn, Michael and Yip, Michael C. and Zhang, Mingtong and Ding, Mingyu and Heo, Minho and Srirama, Mohan Kumar and Sharma, Mohit and Kim, Moo Jin and Kanazawa, Naoaki and Hansen, Nicklas and Heess, Nicolas and Joshi, Nikhil J and Suenderhauf, Niko and Liu, Ning and Di Palo, Norman and Shafiullah, Nur Muhammad Mahi and Mees, Oier and Kroemer, Oliver and Bastani, Osbert and Sanketi, Pannag R and Miller, Patrick Tree and Yin, Patrick and Wohlhart, Paul and Xu, Peng and Fagan, Peter David and Mitrano, Peter and Sermanet, Pierre and Abbeel, Pieter and Sundaresan, Priya and Chen, Qiuyu and Vuong, Quan and Rafailov, Rafael and Tian, Ran and Doshi, Ria and Martín-Martín, Roberto and Baijal, Rohan and Scalise, Rosario and Hendrix, Rose and Lin, Roy and Qian, Runjia and Zhang, Ruohan and Mendonca, Russell and Shah, Rutav and Hoque, Ryan and Julian, Ryan and Bustamante, Samuel and Kirmani, Sean and Levine, Sergey and Lin, Shan and Moore, Sherry and Bahl, Shikhar and Dass, Shivin and Sonawani, Shubham and Song, Shuran and Xu, Sichun and Haldar, Siddhant and Karamcheti, Siddharth and Adebola, Simeon and Guist, Simon and Nasiriany, Soroush and Schaal, Stefan and Welker, Stefan and Tian, Stephen and Ramamoorthy, Subramanian and Dasari, Sudeep and Belkhale, Suneel and Park, Sungjae and Nair, Suraj and Mirchandani, Suvir and Osa, Takayuki and Gupta, Tanmay and Harada, Tatsuya and Matsushima, Tatsuya and Xiao, Ted and Kollar, Thomas and Yu, Tianhe and Ding, Tianli and Davchev, Todor and Zhao, Tony Z. and Armstrong, Travis and Darrell, Trevor and Chung, Trinity and Jain, Vidhi and Vanhoucke, Vincent and Zhan, Wei and Zhou, Wenxuan and Burgard, Wolfram and Chen, Xi and Wang, Xiaolong and Zhu, Xinghao and Geng, Xinyang and Liu, Xiyuan and Liangwei, Xu and Li, Xuanlin and Lu, Yao and Ma, Yecheng Jason and Kim, Yejin and Chebotar, Yevgen and Zhou, Yifan and Zhu, Yifeng and Wu, Yilin and Xu, Ying and Wang, Yixuan and Bisk, Yonatan and Cho, Yoonyoung and Lee, Youngwoon and Cui, Yuchen and Cao, Yue and Wu, Yueh-Hua and Tang, Yujin and Zhu, Yuke and Zhang, Yunchu and Jiang, Yunfan and Li, Yunshuang and Li, Yunzhu and Iwasawa, Yusuke and Matsuo, Yutaka and Ma, Zehan and Xu, Zhuo and Cui, Zichen Jeff and Zhang, Zichen and Lin, Zipeng},
  booktitle= ICRA, 
  title={{Open X-Embodiment}: Robotic Learning Datasets and {RT-X} Models: {Open X-Embodiment Collaboration}}, 
  year={2024},
  pages={6892-6903},
  doi={10.1109/ICRA57147.2024.10611477}}

@inproceedings{khazatsky2024droid,
title = {{DROID}: A large-scale in-the-wild robot manipulation dataset},
author = "Alexander Khazatsky and Karl Pertsch and Suraj Nair and Ashwin Balakrishna and Sudeep Dasari and Siddharth Karamcheti and Soroush Nasiriany and Srirama, Mohan Kumar and Chen, Lawrence Yunliang and Kirsty Ellis and Fagan, Peter David and Joey Hejna and Masha Itkina and Marion Lepert and Ma, Yecheng Jason and Miller, Patrick Tree and Jimmy Wu and Suneel Belkhale and Shivin Dass and Huy Ha and Arhan Jain and Abraham Lee and Youngwoon Lee and Marius Memmel and Sungjae Park and Ilija Radosavovic and Kaiyuan Wang and Albert Zhan and Kevin Black and Cheng Chi and Hatch, Kyle Beltran and Shan Lin and Jingpei Lu and Jean Mercat and Abdul Rehman and Sanketi, Pannag R and Archit Sharma and Cody Simpson and Quan Vuong and Walke, Homer Rich and Blake Wulfe and Ted Xiao and Yang, Jonathan Heewon and Arefeh Yavary and Zhao, Tony Z. and Christopher Agia and Rohan Baijal and Castro, Mateo Guaman and Daphne Chen and Qiuyu Chen and Trinity Chung and Jaimyn Drake and Foster, Ethan Paul and Jensen Gao and Herrera, David Antonio and Minho Heo and Kyle Hsu and Jiaheng Hu and Donovon Jackson and Charlotte Le and Yunshuang Li and Kevin Lin and Roy Lin and Zehan Ma and Abhiram Maddukuri and Suvir Mirchandani and Daniel Morton and Tony Nguyen and Abigail O'Neill and Rosario Scalise and Derick Seale and Victor Son and Stephen Tian and Emi Tran and Andrew Wang and Yilin Wu and Annie Xie and Jingyun Yang and Patrick Yin and Yunchu Zhang and Osbert Bastani and Glen Berseth and Jeannette Bohg and Ken Goldberg and Abhinav Gupta and Abhishek Gupta and Dinesh Jayaraman and Lim, Joseph J and Jitendra Malik and Roberto Mart{\'i}n-Mart{\'i}n and Subramanian Ramamoorthy and Dorsa Sadigh and Shuran Song and Jiajun Wu and Yip, Michael C. and Yuke Zhu and Thomas Kollar and Sergey Levine and Chelsea Finn",
year = "2024",
doi = "10.15607/RSS.2024.XX.120",
series = "Robotics: Science and Systems - Online Proceedings",
booktitle = RSS,
url = "https://roboticsconference.org/2024/",
}

@inproceedings{liu2023libero,
  title     = {{LIBERO}: Benchmarking Knowledge Transfer for
               Lifelong Robot Learning},
  author    = {Liu, Bo and Zhu, Yifeng and Gao, Chongkai
               and Feng, Yihao and Liu, Qiang
               and Zhu, Yuke and Stone, Peter},
  booktitle = NIPS,
  pages     = {44776--44791},
  year      = {2023}
}

@inproceedings{Fei_2026_CVPR,
    author    = {Fei, Senyu and Wang, Siyin and Shi, Junhao and Dai, Zihao and Cai, Jikun and Qian, Pengfang and Ji, Li and He, Xinzhe and Zhang, Shiduo and Fei, Zhaoye and Fu, Jinlan and Gong, Jingjing and Qiu, Xipeng},
    title     = {{LIBERO-Plus}: A Progressive Robustness Benchmark for Visual-Language-Action Models},
    booktitle = CVPR,
    month     = {June},
    year      = {2026},
    pages     = {38574-38583}
}

@article{nvidia2025gr00tn1openfoundation,
      title={{GR00T N1}: An Open Foundation Model for Generalist Humanoid Robots}, 
      author={NVIDIA and Johan Bjorck and Fernando Castañeda and Nikita Cherniadev and Xingye Da and Runyu Ding and Linxi "Jim" Fan and Yu Fang and Dieter Fox and Fengyuan Hu and Spencer Huang and Joel Jang and Zhenyu Jiang and Jan Kautz and Kaushil Kundalia and Lawrence Lao and Zhiqi Li and Zongyu Lin and Kevin Lin and Guilin Liu and Edith Llontop and Loic Magne and Ajay Mandlekar and Avnish Narayan and Soroush Nasiriany and Scott Reed and You Liang Tan and Guanzhi Wang and Zu Wang and Jing Wang and Qi Wang and Jiannan Xiang and Yuqi Xie and Yinzhen Xu and Zhenjia Xu and Seonghyeon Ye and Zhiding Yu and Ao Zhang and Hao Zhang and Yizhou Zhao and Ruijie Zheng and Yuke Zhu},
      journal = {arXiv preprint arXiv:2503.14734},
      year={2025},
      url={https://arxiv.org/abs/2503.14734}, 
}

@article{shukor2025smolvla,
      title={{SmolVLA}: A Vision-Language-Action Model for Affordable and Efficient Robotics}, 
      author={Mustafa Shukor and Dana Aubakirova and Francesco Capuano and Pepijn Kooijmans and Steven Palma and Adil Zouitine and Michel Aractingi and Caroline Pascal and Martino Russi and Andres Marafioti and Simon Alibert and Matthieu Cord and Thomas Wolf and Remi Cadene},
      journal = {arXiv preprint arXiv:2506.01844},
      year={2025},
      url={https://arxiv.org/abs/2506.01844}, 
}

@article{romer2026clare,
  title   = {{CLARE}: Continual Learning for
             Vision-Language-Action Models via Autonomous
             Adapter Routing and Expansion},
  author  = {R{\"o}mer, Ralf and Zhang, Yi and Li, Yuming
             and Schoellig, Angela P.},
  journal = RAL,
  year    = {2026}
}

@inproceedings{11696052,
  title     = {Adaptive Capacity Allocation for Vision Language
               Action Fine-Tuning},
  author    = {Kim, Donghoon and Bae, Minji and Nam, Unghui
               and Kim, Gyeonghun and Lee, Suyun
               and Shim, Kyuhong and Shim, Byonghyo},
  booktitle = ICRA,
  pages     = {8306--8313},
  year      = {2026}
}

@inproceedings{ferchau2026efficiency,
  title     = {On the Efficiency of {LoRA} Fine-Tuning for
               Vision-Language-Action Models in Industrial
               Robotic Manipulation},
  author    = {Ferchau, Finn and Pommer, Daniel
               and Axenie, Cristian},
  booktitle = ICANN,
  pages     = {191--203},
  year      = {2026}
}

@inproceedings{lu2026when,
  title     = {When Would Vision-Proprioception Policies Fail in
               Robotic Manipulation?},
  author    = {Lu, Jingxian and Xia, Wenke and Wu, Yuxuan
               and Lu, Zhiwu and Hu, Di},
  booktitle = ICLR,
  year      = {2026}
}

@inproceedings{hu2022lora,
  title     = {{LoRA}: Low-Rank Adaptation of Large Language
               Models},
  author    = {Hu, Edward J. and Shen, Yelong
               and Wallis, Phillip and Allen-Zhu, Zeyuan
               and Li, Yuanzhi and Wang, Shean
               and Wang, Lu and Chen, Weizhu},
  booktitle = ICLR,
  year      = {2022}
}

@inproceedings{zhang2023adaptive,
  title     = {Adaptive Budget Allocation for Parameter-Efficient
               Fine-Tuning},
  author    = {Zhang, Qingru and Chen, Minshuo
               and Bukharin, Alexander and He, Pengcheng
               and Cheng, Yu and Chen, Weizhu and Zhao, Tuo},
  booktitle = ICLR,
  year      = {2023}
}

@inproceedings{valipour-etal-2023-dylora,
  title     = {{DyLoRA}: Parameter-Efficient Tuning of
               Pre-trained Models using Dynamic Search-Free
               Low-Rank Adaptation},
  author    = {Valipour, Mojtaba and Rezagholizadeh, Mehdi
               and Kobyzev, Ivan and Ghodsi, Ali},
  booktitle = EACL,
  pages     = {3274--3287},
  year      = {2023}
}

@inproceedings{ICLR2025_48c368f1,
  title     = {{HiRA}: Parameter-Efficient Hadamard High-Rank
               Adaptation for Large Language Models},
  author    = {Huang, Qiushi and Ko, Tom and Zhuang, Zhan
               and Tang, Lilian and Zhang, Yu},
  booktitle = ICLR,
  pages     = {29614--29633},
  year      = {2025}
}

@inproceedings{
albert2025randlora,
title={{RandLoRA}: Full rank parameter-efficient fine-tuning of large models},
author={Paul Albert and Frederic Z. Zhang and Hemanth Saratchandran and Cristian Rodriguez-Opazo and Anton van den Hengel and Ehsan Abbasnejad},
booktitle= ICLR,
year={2025},
url={https://openreview.net/forum?id=Hn5eoTunHN}
}

@inproceedings{bhardwaj2024sparse,
 author = {Bhardwaj, Kartikeya and Pandey, Nilesh Prasad and Priyadarshi, Sweta and Ganapathy, Viswanath and Kadambi, Shreya and Esteves, Rafael and Borse, Shubhankar and Whatmough, Paul and Garrepalli, Risheek and Van Baalen, Mart and Teague, Harris and Nagel, Markus},
 booktitle = NIPS,
 doi = {10.52202/079017-0438},
 pages = {13685--13715},
 title = {Sparse High Rank Adapters},
 url = {https://proceedings.neurips.cc/paper_files/paper/2024/file/18c0102cb7f1a02c14f0929089b2e576-Paper-Conference.pdf},
 volume = {37},
 year = {2024}
}

@inproceedings{singhal2026abba,
  title     = {{ABBA}-Adapters: Efficient and Expressive
               Fine-Tuning of Foundation Models},
  author    = {Singhal, Raghav and Ponkshe, Kaustubh
               and Vartak, Rohit and Vepakomma, Praneeth},
  booktitle = ICLR,
  pages     = {130748--130769},
  year      = {2026}
}

@inproceedings{liu2024dora,
  title     = {{DoRA}: Weight-Decomposed Low-Rank Adaptation},
  author    = {Liu, Shih-Yang and Wang, Chien-Yi
               and Yin, Hongxu and Molchanov, Pavlo
               and Wang, Yu-Chiang Frank
               and Cheng, Kwang-Ting and Chen, Min-Hung},
  booktitle = ICML,
  year      = {2024}
}

@inproceedings{bini2025decoupling,
  title     = {Decoupling Angles and Strength in Low-Rank
               Adaptation},
  author    = {Bini, Massimo and Girrbach, Leander
               and Akata, Zeynep},
  booktitle = ICLR,
  pages     = {20216--20233},
  year      = {2025}
}

@inproceedings{meng2024pissa,
  title     = {{PiSSA}: Principal Singular Values and Singular
               Vectors Adaptation of Large Language Models},
  author    = {Meng, Fanxu and Wang, Zhaohui and Zhang, Muhan},
  booktitle = NIPS,
  pages     = {121038--121072},
  year      = {2024}
}

@inproceedings{wang2024lora,
  title     = {{LoRA-GA}: Low-Rank Adaptation with Gradient
               Approximation},
  author    = {Wang, Shaowen and Yu, Linxi and Li, Jian},
  booktitle = NIPS,
  pages     = {54905--54931},
  year      = {2024}
}

@inproceedings{11443612,
  title     = {{AIRA}: Activation-Informed Low-Rank Adaptation
               for Large Models},
  author    = {Li, Lujun and Li, Dezhi and Lin, Cheng
               and Li, Wei and Xue, Wei and Han, Sirui
               and Guo, Yike},
  booktitle = ICCV,
  pages     = {1729--1739},
  year      = {2025}
}

@inproceedings{jung2025gralora,
  title     = {{GraLoRA}: Granular Low-Rank Adaptation for
               Parameter-Efficient Fine-Tuning},
  author    = {Jung, Yeonjoon and Ahn, Daehyun
               and Kim, Hyungjun and Kim, Taesu
               and Park, Eunhyeok},
  booktitle = NIPS,
  year      = {2025}
}

@inproceedings{hayou2024lora,
  title     = {{LoRA+}: Efficient Low Rank Adaptation of Large
               Models},
  author    = {Hayou, Soufiane and Ghosh, Nikhil and Yu, Bin},
  booktitle = ICML,
  pages     = {17783--17806},
  year      = {2024}
}

@inproceedings{soboleva2026t,
  title     = {{T-LoRA}: Single Image Diffusion Model
               Customization without Overfitting},
  author    = {Soboleva, Vera and Alanov, Aibek
               and Kuznetsov, Andrey and Sobolev, Konstantin},
  booktitle = AAAI,
  pages     = {9051--9059},
  year      = {2026}
}

@inproceedings{wu2024mixture,
  title     = {Mixture of {LoRA} Experts},
  author    = {Wu, Xun and Huang, Shaohan and Wei, Furu},
  booktitle = ICLR,
  year      = {2024}
}

@inproceedings{tian2024hydralora,
  title     = {{HydraLoRA}: An Asymmetric {LoRA} Architecture for
               Efficient Fine-Tuning},
  author    = {Tian, Chunlin and Shi, Zhan and Guo, Zhijiang
               and Li, Li and Xu, Cheng-Zhong},
  booktitle = NIPS,
  pages     = {9565--9584},
  year      = {2024}
}

@inproceedings{NEURIPS2025_c8d606e3,
  title     = {{MokA}: Multimodal Low-Rank Adaptation for
               {MLLMs}},
  author    = {Wei, Yake and Miao, Yu and Zhou, Dongzhan
               and Hu, Di},
  booktitle = NIPS,
  pages     = {137470--137492},
  year      = {2025}
}

@inproceedings{Zhang_2026_CVPR,
  title     = {Parameter-Efficient Adaptation for {MLLMs} via
               Implicit Modality Decomposition},
  author    = {Zhang, Mingfang and Wang, Yunhong
               and Wang, Lu and Chen, Jiaxin},
  booktitle = CVPR,
  pages     = {37745--37755},
  year      = {2026}
}

@inproceedings{Zhang_Meng_Ren_Wang_2026,
  title     = {{HALoRA}: Low-Rank Adaptation with Hierarchical
               Budget Allocation for Efficient Vision-Language
               Alignment},
  author    = {Zhang, Letian and Meng, GuangHao
               and Ren, XuDong and Wang, Jinpeng},
  booktitle = AAAI,
  pages     = {28283--28291},
  year      = {2026}
}

@inproceedings{wang2020makes,
  title     = {What Makes Training Multi-Modal Classification
               Networks Hard?},
  author    = {Wang, Weiyao and Tran, Du and Feiszli, Matt},
  booktitle = CVPR,
  pages     = {12695--12705},
  year      = {2020}
}

@inproceedings{peng2022balanced,
  title     = {Balanced Multimodal Learning via On-the-Fly
               Gradient Modulation},
  author    = {Peng, Xiaokang and Wei, Yake and Deng, Andong
               and Wang, Dong and Hu, Di},
  booktitle = CVPR,
  pages     = {8228--8237},
  year      = {2022}
}

@inproceedings{pmlr-v162-wu22d,
  title     = {Characterizing and Overcoming the Greedy Nature of
               Learning in Multi-modal Deep Neural Networks},
  author    = {Wu, Nan and Jastrzebski, Stanislaw
               and Cho, Kyunghyun and Geras, Krzysztof J.},
  booktitle = ICML,
  pages     = {24043--24055},
  year      = {2022}
}

@article{oquab2024dinov,
title={{DINO}v2: Learning Robust Visual Features without Supervision},
author={Maxime Oquab and Timoth{\'e}e Darcet and Th{\'e}o Moutakanni and Huy V. Vo and Marc Szafraniec and Vasil Khalidov and Pierre Fernandez and Daniel HAZIZA and Francisco Massa and Alaaeldin El-Nouby and Mido Assran and Nicolas Ballas and Wojciech Galuba and Russell Howes and Po-Yao Huang and Shang-Wen Li and Ishan Misra and Michael Rabbat and Vasu Sharma and Gabriel Synnaeve and Hu Xu and Herve Jegou and Julien Mairal and Patrick Labatut and Armand Joulin and Piotr Bojanowski},
journal = TMLR,
issn={2835-8856},
year={2024},
url={https://openreview.net/forum?id=a68SUt6zFt},
}

@InProceedings{radford2021learning,
  title = 	 {Learning Transferable Visual Models From Natural Language Supervision},
  author =       {Radford, Alec and Kim, Jong Wook and Hallacy, Chris and Ramesh, Aditya and Goh, Gabriel and Agarwal, Sandhini and Sastry, Girish and Askell, Amanda and Mishkin, Pamela and Clark, Jack and Krueger, Gretchen and Sutskever, Ilya},
  booktitle = ICML,
  pages = 	 {8748--8763},
  year = 	 {2021},
  volume = 	 {139},
  url = 	 {https://proceedings.mlr.press/v139/radford21a.html},
}

@inproceedings{peebles2023scalable,
  title     = {Scalable Diffusion Models with Transformers},
  author    = {Peebles, William and Xie, Saining},
  booktitle = ICCV,
  pages     = {4172--4182},
  year      = {2023}
}

@inproceedings{lipman2023flow,
  title     = {Flow Matching for Generative Modeling},
  author    = {Lipman, Yaron and Chen, Ricky T. Q.
               and Ben-Hamu, Heli and Nickel, Maximilian
               and Le, Matthew},
  booktitle = ICLR,
  year      = {2023}
}

@inproceedings{zhang2019root,
  title={Root mean square layer normalization},
  author={Zhang, Biao and Sennrich, Rico},
  booktitle = NIPS,
  volume={32},
  year={2019}
}

@inproceedings{
luo2026keeplora,
title={KeepLo{RA}: Continual Learning with Residual Gradient Adaptation},
author={Mao-Lin Luo and Zi-Hao Zhou and Yi-Lin Zhang and Yuanyu Wan and Min-Ling Zhang and Tong Wei},
booktitle= ICLR,
year={2026},
url={https://openreview.net/forum?id=T3Vc5fkTzV}
}

@inproceedings{lora-drop-2025,
    title = "{L}o{RA}-drop: Efficient {L}o{RA} Parameter Pruning based on Output Evaluation",
    author = "Zhou, Hongyun  and
      Lu, Xiangyu  and
      Xu, Wang  and
      Zhu, Conghui  and
      Zhao, Tiejun  and
      Yang, Muyun",
    editor = "Rambow, Owen  and
      Wanner, Leo  and
      Apidianaki, Marianna  and
      Al-Khalifa, Hend  and
      Eugenio, Barbara Di  and
      Schockaert, Steven",
    booktitle = COLING,
    month = jan,
    year = "2025",
    address = "Abu Dhabi, UAE",
    publisher = "Association for Computational Linguistics",
    url = "https://aclanthology.org/2025.coling-main.371/",
    pages = "5530--5543",
}
}

\clearpage
\appendix
\section*{Appendix}
\setcounter{figure}{0}
\renewcommand{\thefigure}{S\arabic{figure}}

\setcounter{table}{0}
\renewcommand{\thetable}{S\arabic{table}}

\noindent In this Appendix, we outline our experimental setup and baselines, present supplementary results across various tasks, and offer additional empirical analyses. Each section is organized as follows:

\begin{itemize}
    \item Appendix~\ref{sec:supp_impl} describes the baselines and the setup for simulation and real-world experiments.
    \item Appendix~\ref{sec:additional_experiments} reports results with a different policy, joint training, single-view inputs, and a larger adaptation budget on LIBERO-Plus.
    \item Appendix~\ref{sec:additional_analyses} extends the proprioceptive subspace analysis and analyzes failures by observed contact and grasp.
\end{itemize}

\section{Experimental Setup}\label{sec:supp_impl}

\subsection{Baseline Details}
We compare our method against the following low-rank adaptation baselines, denoting the pretrained weights by $W_0$, the additive update by $\Delta W$, and the elementwise product by $\odot$ (omitting fixed scaling constants for clarity).

\smallskip
\noindent\textbf{LoRA}~\cite{hu2022lora} freezes $W_0$ and learns $\Delta W = BA$, where $A$ projects the input to $r$ dimensions and $B$ maps the result to the output space. The update has rank at most $r$ and can be merged into $W_0$ before inference.

\smallskip
\noindent\textbf{AdaLoRA}~\cite{zhang2023adaptive} represents each update as $P\Lambda Q$, where each diagonal entry of $\Lambda$ scales a rank-one component. During training, it prunes low-importance components across weight matrices to meet a global rank budget.

\smallskip
\noindent\textbf{SHiRA}~\cite{bhardwaj2024sparse} uses a sparse mask to select individual pretrained weights for direct fine-tuning. The resulting update can have high rank, and applying an adapter requires writing only the selected entries.

\smallskip
\noindent\textbf{DeLoRA}~\cite{bini2025decoupling} normalizes both vectors in each rank-one term $b_i a_i^\top$ of $BA$. It scales the average of these normalized outer products by $\lambda\lVert W_0\rVert_F$, where the learned, matrix-specific scalar $\lambda$ controls the adaptation strength.

\smallskip
\noindent\textbf{GraLoRA}~\cite{jung2025gralora} partitions each weight matrix into a $k\times k$ grid and learns an independent rank-$(r/k)$ update for each block. This preserves the parameter count of a rank-$r$ LoRA while allowing the assembled update to exceed rank $r$.

\smallskip
\noindent\textbf{HiRA}~\cite{ICLR2025_48c368f1} defines $\Delta W = W_0 \odot (BA)$, where each entry of $BA$ scales the corresponding pretrained weight, enabling $\Delta W$ to achieve higher rank than $BA$.

\smallskip
\noindent\textbf{RandLoRA}~\cite{albert2025randlora} combines fixed random matrices $B_j$ and $A$ with trainable diagonal scaling matrices $\Lambda_j$ and $\Gamma_j$. The update sums $n$ low-rank terms, $\Delta W = \sum_{j=1}^{n} B_j \Lambda_j A \Gamma_j$ and can attain full rank with sufficiently many terms. 

\smallskip
\noindent\textbf{MokA}~\cite{NEURIPS2025_c8d606e3} uses a separate down-projection for each input modality and a shared up-projection. As indicated in our main content, we report their baseline ``Uni LoRA + MM LoRA''. The adapter is a standard LoRA path plus a modality-specific compression path with a linear fusion.

\smallskip
\noindent\textbf{ABBA}~\cite{singhal2026abba} learns two low-rank matrices and forms their elementwise product, $\Delta W = (B_1 A_1) \odot (B_2 A_2)$. If the two matrices have ranks $r_1$ and $r_2$, the update can reach rank $r_1r_2$ when its dimensions permit.

\subsection{Simulation}
\paragraph{Policy and Adapter placement.}
We use the DiT-flow VLA policy from CLARE. The policy is conditioned on a task instruction and two observation steps. Each observation contains two 256 x 256 RGB images (wrist and third-person views) and an 8-dimensional state describing the end-effector position, orientation, and gripper configuration (proprioception). The policy predicts a 16-step action chunk and executes its first 8 actions before generating the next chunk. A frozen DINOv2 ViT-B/14 encodes each image, and its CLS token is projected to 512 dimensions. The four images across the two observation steps provide 2,048 visual features. The task instruction goes through a CLIP text encoder and is projected to 512 dimensions. The two normalized state vectors are concatenated into a 16-dimensional vector without any projection. Concatenating all three together yields a 2,576-dimensional conditioning vector. A global conditioning projection maps this vector to the action expert's 512 hidden dimensions. The action expert consists of six blocks, each with 16 attention heads and a feed-forward dimension of 4,096. AdaLN-based layers modulate these blocks. We insert a single adapter in the global conditioning projection prior to the action expert. 

\paragraph{Training and Evaluation.}
We evaluate the adapters on three LIBERO and LIBERO-Plus suites. All adapter methods share the same training configuration, except for rank configurations that approximately match the number of trainable parameters. Each adapter is trained on a single NVIDIA RTX 4090 GPU for 200K steps with a batch size of 32. We use Adam with $\beta_1 = 0.95$ and $\beta_2 = 0.999$, a learning rate of $1 \times 10^{-4}$, and weight decay of $10^{-6}$. The learning rate follows a cosine decay schedule after 500 warm-up steps, with the gradient clipping threshold set to 10. At inference, we generate action chunks using 100 flow steps and clip the predicted actions to [-1,1]. We evaluate each adapter on 5 seeds for each suite, consisting of 1,500 rollouts per seed, yielding 7,500 rollouts per method. For LIBERO-Plus, we simply reuse the adapters trained on the LIBERO suites without any further adaptation. We evaluate on a single seed across all perturbation types. For the sensor noise we do not include the glass blur category. In a single seed, each adapter performs a total of 7,244 rollouts. 

\subsection{Real-World Evaluation}

\paragraph{Training and Evaluation Details.}
For our real-world experiments, we pretrain our model on 975 demonstrations spanning 10 tasks with varied objects and scenes. We collect these demonstrations in two scenarios. In the first, the robot grasps LEGO blocks of different colors from five starting positions and places them at a target location. In the second, the robot grasps golf balls of different colors, whose shape makes grasping particularly challenging. The balls are picked from various positions on the same plate and placed at one of the five target locations. 

We use the same model as in our main experiments, keeping the encoders frozen and training only the DiT action head on 425,753 frames. We retain the hyperparameters from our simulation experiments but pretrain for 100,000 optimization steps. Unlike simulation, we use three cameras (front, top, and gripper) with a resolution of 320x240 pixels. The state and action spaces are each six-dimensional. We set the action horizon to 24, execute the first 12 actions, and use 20 integration steps. The conditioning projection maps a 3,596-dimensional input to 512 dimensions, combining 512 text features, 12 state features, and 3,072 visual features. 

For fine-tuning, we collect 300 additional demonstrations across four target tasks, with 75 demonstrations per task and 154,366 frames in total. Each task involves picking up a single block and moving it to a target location. We insert each adapter into the global conditioning projection plus LoRA adapters in the FFN and Attention layers of the DiT action head. We perform 200,000 optimization steps using the same hyperparameters as pretraining. 

\section{Additional Experimental Results}
\label{sec:additional_experiments}

\subsection{Single-view Experiments.} In our main experiments, the policy receives observations from both the third-person camera and the mounted camera in the robot wrist. We test whether our results hold when training the adapter with only the third-person camera and proprioception. We follow the exact same training and evaluation protocols, and use the same policy. We use the same training and evaluation protocols. The only difference is the dimensionality of the conditioning vector, which is reduced to 1,552 dimensions which also reduces the trainable parameters.  As shown in Table~\ref{tab:method_comparison}, \ours achieves the highest average success rate (57.7\%) outperforming the strongest baseline, RandLoRA (54.6\%), by 3.1\%p while using fewer parameters. The gains are larger on Spatial (+3.7\%p over ABBA) and Long (+2.7\%p over MokA), while being competitive with the best baseline on Goal. This supports the superiority of our method observed in the main content.
\begin{table}[!t]
\centering
\caption{
\textbf{Comparison of adapter methods on LIBERO with a single camera view.}
We train and evaluate adapters with proprioception and third-view camera only.
Success rate is reported in \%.
}
\label{tab:method_comparison}

\footnotesize
\setlength{\tabcolsep}{1pt}
\renewcommand{\arraystretch}{1.15}
\setlength{\aboverulesep}{2pt}
\setlength{\belowrulesep}{2pt}

\begin{tabularx}{\columnwidth}{
  @{}
  >{\columncolor{white}[0pt][\tabcolsep]}l<{\hspace{2pt}} |
  >{\hspace{2pt}}c<{\hspace{2pt}} |
  *{3}{>{\centering\arraybackslash}X} |
  >{\columncolor{white}[\tabcolsep][0pt]
    \centering\arraybackslash}X
  @{}
}
\toprule
\textbf{Method}
& \textbf{Parameter}
& \textbf{Spatial}
& \textbf{Goal}
& \textbf{Long}
& \textbf{Avg.} \\
\midrule

LoRA~\cite{hu2022lora}
& 18,576
& 57.4{\scriptsize$\pm$1.6} & 66.8{\scriptsize$\pm$2.0} & 31.0{\scriptsize$\pm$1.7} & 51.7{\scriptsize$\pm$0.9} \\

GraLoRA~\cite{jung2025gralora}
& 16,512
& 54.8{\scriptsize$\pm$1.9} & 68.0{\scriptsize$\pm$1.7} & 28.5{\scriptsize$\pm$0.9} & 50.5{\scriptsize$\pm$1.1} \\

RandLoRA~\cite{albert2025randlora}
& 21,000
& 57.6{\scriptsize$\pm$1.7} & \textbf{73.3}{\scriptsize$\pm$1.1} & 32.9{\scriptsize$\pm$1.7} & 54.6{\scriptsize$\pm$1.3} \\

MokA~\cite{NEURIPS2025_c8d606e3}
& 21,648
& 58.6{\scriptsize$\pm$1.5} & 67.4{\scriptsize$\pm$1.8} & 33.2{\scriptsize$\pm$1.8} & 53.1{\scriptsize$\pm$0.5} \\

ABBA~\cite{singhal2026abba}
& 20,640
& 60.4{\scriptsize$\pm$1.3} & 70.2{\scriptsize$\pm$1.6} & 31.1{\scriptsize$\pm$1.3} & 53.9{\scriptsize$\pm$0.5} \\

\midrule

\rowcolor[gray]{0.95}
\ours
& 20,208
& \textbf{64.1}{\scriptsize$\pm$0.8} & 73.1{\scriptsize$\pm$2.8} & \textbf{35.9}{\scriptsize$\pm$1.3} & \textbf{57.7}{\scriptsize$\pm$1.2} \\

\bottomrule
\end{tabularx}
\end{table}

\subsection{Joint Training Experiments.} In our main experiments, we train each adapter with tasks for each specific suite. We complement that setting by training all adapters using tasks from all three suites, resulting in a single adapter that is evaluated in all three suites. Again, we follow the same training and evaluation protocols, with the difference that we perform 400,000 optimization steps during training. We sample the data such that for each batch, 30\% is data from Goal, 30\% from Spatial, and 40\% from Long. As observed in Table~\ref{tab:method_comparison_joint}, \ours achieves the highest average success rate (46.3\%), outperforming all baselines on average. Under this challenging setting, only ABBA (45.6\%) is relatively close to the performance of our method, while methods such as RandLoRA, one of the best baselines in our main experiments, is 6.6\%p behind.
\begin{table}[!t]
\centering
\caption{
\textbf{Comparison of adapter methods on LIBERO.}
Adapters are jointly trained on all suites and evaluated under the standard setting with both camera views and proprioception.
Success rate reported in \%.
}
\label{tab:method_comparison_joint}

\footnotesize
\setlength{\tabcolsep}{1pt}
\renewcommand{\arraystretch}{1.15}
\setlength{\aboverulesep}{2pt}
\setlength{\belowrulesep}{2pt}

\begin{tabularx}{\columnwidth}{
  @{}
  >{\columncolor{white}[0pt][\tabcolsep]}l<{\hspace{2pt}} |
  >{\hspace{2pt}}c<{\hspace{2pt}} |
  *{3}{>{\centering\arraybackslash}X} |
  >{\columncolor{white}[\tabcolsep][0pt]
    \centering\arraybackslash}X
  @{}
}
\toprule
\textbf{Method}
& \textbf{Parameter}
& \textbf{Spatial}
& \textbf{Goal}
& \textbf{Long}
& \textbf{Avg.} \\
\midrule

LoRA~\cite{hu2022lora}
& 27,792
& 38.2{\scriptsize$\pm$1.7} & 47.9{\scriptsize$\pm$2.3} & 23.9{\scriptsize$\pm$1.1} & 36.7{\scriptsize$\pm$1.4} \\

GraLoRA~\cite{jung2025gralora}
& 24,704
& 41.6{\scriptsize$\pm$2.3} & 49.5{\scriptsize$\pm$2.0} & 22.5{\scriptsize$\pm$1.5} & 37.9{\scriptsize$\pm$1.1} \\

RandLoRA~\cite{albert2025randlora}
& 27,144
& 38.3{\scriptsize$\pm$0.6} & 53.8{\scriptsize$\pm$2.0} & 27.0{\scriptsize$\pm$1.5} & 39.7{\scriptsize$\pm$0.6} \\

MokA~\cite{NEURIPS2025_c8d606e3}
& 27,792
& 45.0{\scriptsize$\pm$1.7} & 55.6{\scriptsize$\pm$0.8} & \textbf{29.3}{\scriptsize$\pm$1.7} & 43.3{\scriptsize$\pm$0.7} \\

ABBA~\cite{singhal2026abba}
& 30,880
& 49.5{\scriptsize$\pm$2.5} & 58.8{\scriptsize$\pm$2.4} & 28.4{\scriptsize$\pm$2.1} & 45.6{\scriptsize$\pm$0.6} \\

\midrule

\rowcolor[gray]{0.95}
\ours
& 28,400
& \textbf{54.2}{\scriptsize$\pm$1.9} & \textbf{59.2}{\scriptsize$\pm$0.6} & 25.6{\scriptsize$\pm$0.9} & \textbf{46.3}{\scriptsize$\pm$0.6} \\

\bottomrule
\end{tabularx}
\end{table}

\subsection{Extended LIBERO-Plus Experiments.}
\begin{table}[!t]
\centering
\caption{
\textbf{Robustness under different perturbations.}
We compare adaptation methods with increased budget across perturbation types on LIBERO-Plus.
Scores (\%) are weighted by the number of evaluated episodes across Spatial, Long, and Goal.
Gra. and Rand. denote GraLoRA and RandLoRA, respectively.
Avg. is the overall success rate pooled across all suites and perturbation types.
Sensor noise excludes Glass Blur.
Best results per row are highlighted in bold; second-best are underlined.
}
\label{tab:libero-plus_large}

\footnotesize
\setlength{\tabcolsep}{1pt}
\renewcommand{\arraystretch}{1.15}
\setlength{\aboverulesep}{2pt}
\setlength{\belowrulesep}{2pt}

\begin{tabularx}{\columnwidth}{
  @{}
  l<{\hspace{2pt}} |
  *{5}{>{\centering\arraybackslash}X} |
  >{\centering\arraybackslash}X
  @{}
}
\toprule
\textbf{Perturbation}
& \textbf{LoRA}
& \textbf{Gra.}
& \textbf{Rand.}
& \textbf{MokA}
& \textbf{ABBA}
& \textbf{\ours} \\
\midrule

Lighting
& 45.2 & 40.7 & 41.0 & 42.5 & \underline{50.8} & \textbf{52.9} \\

Background
& 23.3 & 21.6 & 11.1 & 22.1 & \textbf{26.0} & \underline{25.0} \\

Robot init.
& 32.0 & 33.5 & 28.6 & 35.2 & \underline{35.9} & \textbf{38.5} \\

Object layout
& 34.2 & \underline{42.6} & 36.5 & 37.7 & 38.9 & \textbf{43.5} \\

Sensor noise
& 8.5 & \underline{11.4} & 5.9 & 8.1 & 6.5 & \textbf{12.2} \\

Camera
& 8.2 & \underline{10.5} & 5.8 & 9.7 & 9.2 & \textbf{13.3} \\

Language
& 11.2 & \textbf{14.2} & \underline{13.4} & 11.5 & 10.8 & 11.3 \\

\midrule
\rowcolor[gray]{0.95}
\textbf{Avg.}
& 22.6 & 24.6 & 20.1 & 23.4 & \underline{24.7} & \textbf{27.5} \\

\bottomrule
\end{tabularx}
\end{table}

In the main paper, we evaluate robustness on LIBERO-Plus using adapters trained under the main adaptation configuration ($\approx$28K parameters).
To test whether these robustness gains hold at higher capacity, we repeat the evaluation with the checkpoints trained under the increased adaptation budget ($\approx$43K parameters), again without additional fine-tuning.
Following the protocol in \Cref{sec:supp_impl}, each method is evaluated on a single seed across all seven perturbation categories, excluding Glass Blur from sensor noise.
We report the success rate for each perturbation category, weighted by the number of evaluated episodes across the Spatial, Goal, and Long suites, along with the overall success rate pooled across all suites and perturbations.

As shown in \Cref{tab:libero-plus_large}, \ours achieves the highest overall success rate of 27.5\%, outperforming LoRA by 4.9\%p and the strongest baseline ABBA by 2.8\%p.
Whereas our method leads the best baseline by 0.4\%p under the main budget, its margin widens to 2.8\%p at the larger budget.
Notably, our method retains its advantage under robot initial state shifts (+2.6\%p over ABBA and +6.5\%p over LoRA) and achieves clear gains under visual degradations such as camera shifts (+2.8\%p over GraLoRA) and sensor noise (+0.8\%p over GraLoRA).
This suggests that stronger use of proprioception helps maintain reliable control when visual inputs are degraded or the robot starts from perturbed configurations.
Consistent with the standard LIBERO results under the increased budget, GraLoRA rises substantially to 24.6\%, whereas RandLoRA again shows the lowest overall robustness at 20.1\%.
Together, these results confirm that ProLA's robustness advantage persists and strengthens as adaptation capacity grows.

\subsection{ProLA on Other Policies.} In the main paper, we extensively experimented with different adapters on a single policy. We complement the results obtained in the main paper by including a second policy. We experiment using Diffusion Policy, which replaces the AdaLN-based DiT action expert with a 1-D convolutional UNet modulated by FiLM layers. We use DINOv2 and CLIP as encoders. The 1-D convolutional UNet has downsampling dimensions of 256, 512, and 1024. This policy follows the same setup as the prior experiments: inputs, outputs, training, and validation. We use DDPM with 100 training timesteps and a squared-cosine noise schedule. Every UNet block receives the same 2704-dimensional vector consisting of 128 time dimensions, 512 text dimensions, 16 state dimensions, and 2048 image dimensions. The adapters are placed in the 12 conditioning linear layers in the FiLM modules, one per UNet block. The adapter baselines include the time dimensions as input. MokA provides an additional matrix A for the time dimensions. \ours does not receive the time dimensions directly and follows its original design, inserting the timestep into the gate network. As observed in Table~\ref{tab:diff_policy}, \ours achieves the highest average success rate of 67.4\%, outperforming the best baseline by 4.0\%p. This result highlights that our method improves adaptation performance across different backbones.

\begin{table}[!t]
\centering
\caption{
\textbf{Comparison of adapter methods on LIBERO with Diffusion Policy.}
We replace the AdaLN-based transformer action expert with a 1D convolutional U-Net action expert modulated by FiLM layers.
Success rate reported in \%.
}
\label{tab:diff_policy}

\footnotesize
\setlength{\tabcolsep}{1pt}
\renewcommand{\arraystretch}{1.15}
\setlength{\aboverulesep}{2pt}
\setlength{\belowrulesep}{2pt}

\begin{tabularx}{\columnwidth}{
  @{}
  >{\columncolor{white}[0pt][\tabcolsep]}l<{\hspace{2pt}} |
  >{\hspace{2pt}}c<{\hspace{2pt}} |
  *{3}{>{\centering\arraybackslash}X} |
  >{\columncolor{white}[\tabcolsep][0pt]
    \centering\arraybackslash}X
  @{}
}
\toprule
\textbf{Method}
& \textbf{Parameter}
& \textbf{Spatial}
& \textbf{Goal}
& \textbf{Long}
& \textbf{Avg.} \\
\midrule

LoRA~\cite{hu2022lora}
& 421,056
& 68.2{\scriptsize$\pm$1.4} & 73.9{\scriptsize$\pm$2.4} & 39.3{\scriptsize$\pm$1.0} & 60.5{\scriptsize$\pm$1.0} \\

GraLoRA~\cite{jung2025gralora}
& 374,272
& 68.0{\scriptsize$\pm$0.9} & 72.2{\scriptsize$\pm$3.2} & 36.6{\scriptsize$\pm$1.9} & 58.9{\scriptsize$\pm$1.4} \\

RandLoRA~\cite{albert2025randlora}
& 424,072
& 70.9{\scriptsize$\pm$2.3} & 74.9{\scriptsize$\pm$2.8} & 39.4{\scriptsize$\pm$2.3} & 61.7{\scriptsize$\pm$2.0} \\

MokA~\cite{NEURIPS2025_c8d606e3}
& 450,240
& 72.4{\scriptsize$\pm$2.0} & 76.0{\scriptsize$\pm$0.4} & 41.8{\scriptsize$\pm$2.6} & 63.4{\scriptsize$\pm$1.1} \\

ABBA~\cite{singhal2026abba}
& 467,840
& 73.8{\scriptsize$\pm$2.0} & 73.6{\scriptsize$\pm$1.7} & 38.8{\scriptsize$\pm$2.5} & 62.1{\scriptsize$\pm$1.4} \\

\midrule

\rowcolor[gray]{0.95}
ProLA
& 439,104
& \textbf{78.1}{\scriptsize$\pm$1.2} & \textbf{80.2}{\scriptsize$\pm$1.6} & \textbf{44.0}{\scriptsize$\pm$1.4} & \textbf{67.4}{\scriptsize$\pm$1.1} \\

\bottomrule
\end{tabularx}
\end{table}

\section{Additional Analyses}\label{sec:additional_analyses}

\subsection{Proprioceptive Subspace Analysis}

\begin{figure}[t]
    \centering
    \includegraphics[width=\linewidth]{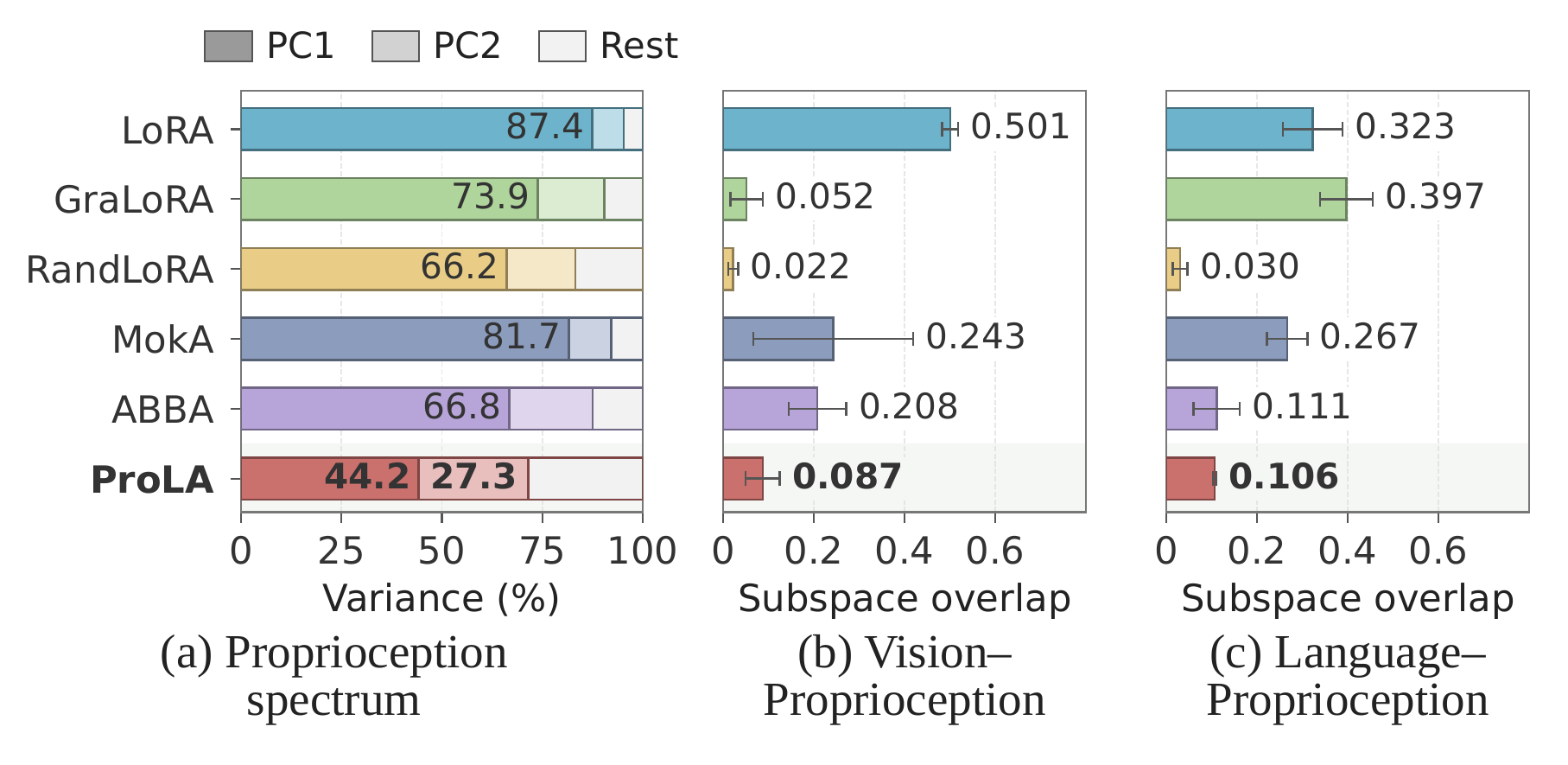}
    \caption{
    \textbf{Proprioceptive variation and cross-modal overlap across adaptation methods.} (a) \ours has the smallest first-component share, spreading adapter output variance most evenly across principal components. (b,c) State--vision and state--text overlap between the top-three principal subspaces of each modality (0 for orthogonal, 1 for identical). Results are averaged over LIBERO-Spatial, Goal, and Long; error bars show one standard deviation across suites.
    }
    \label{fig:svd_analysis_all}
\end{figure}

We extend the analysis in the main paper to GraLoRA, RandLoRA, MokA, and ABBA, using the same 2,000 matched observations per suite. 
Subspace overlap is defined as $\frac{1}{k}\|Q_p^{\top}Q_m\|_F^2$, where $Q_p$ and $Q_m$ contain the top-$k$ ($k=3$) right singular vectors of proprioception and modality $m$, following LoRA~\cite{hu2022lora}. As shown in \Cref{fig:svd_analysis_all}(a), the concentration observed for LoRA is shared by existing adapters: their first component alone explains 66.2--87.4\% of the proprioceptive variance, compared with 44.2\% for \ours. In \Cref{fig:svd_analysis_all}(b,c), our method keeps both state--vision and state--text overlap low (0.087 and 0.106). RandLoRA shows even lower overlap (0.022 and 0.030), yet its first component still explains 66.2\% of the variance, indicating that its proprioceptive variation is separated from the other modalities but remains concentrated along few directions. Thus, \ours exhibits both a broad variance distribution and low cross-modal overlap.

\subsection{Failure Analysis}

\begin{figure}[!t]
\centering
\includegraphics[width=\linewidth]{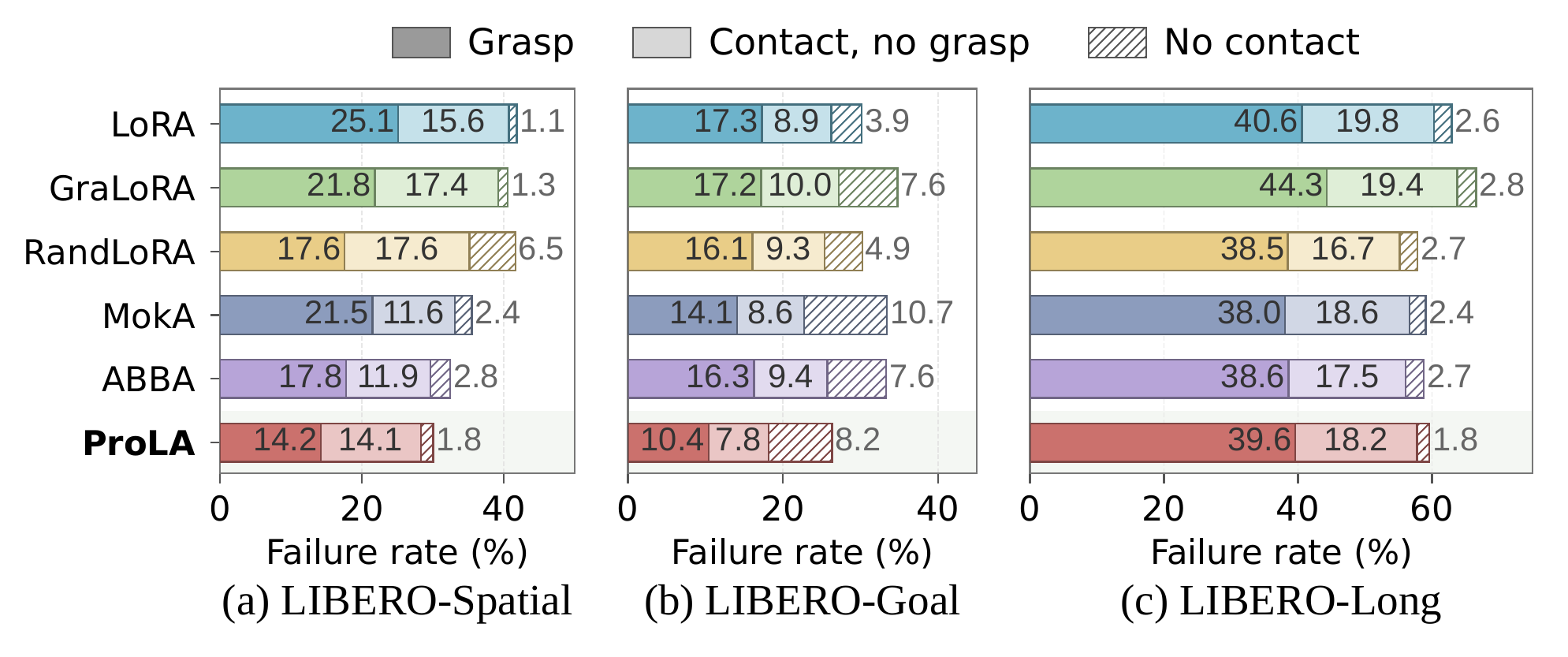}
\caption{
\textbf{Failure composition by observed contact and grasp.}
Each failed rollout is assigned to one of three categories based on its observed contact with the target object: grasp (both fingerpads in contact), contact without a grasp, or no contact.
\ours has the fewest failures after an observed grasp on Spatial and Goal.
}
\label{fig:failure_mode}
\end{figure}

In \Cref{fig:failure_mode}, we compare existing full modality input rollouts of LoRA, ABBA, RandLoRA,
MokA, GraLoRA, and \ours from a second evaluation run, separate from Table~\textcolor{cvprblue}{1}.
We use 27 object-transport tasks: 10 Spatial, seven Goal, and 10 Long, excluding drawer opening, plate pushing, and stove switching from Goal.
Each adapter is evaluated with 50 official initial states and five evaluation seeds per task, yielding 40,500 analyzed rollouts.
The analysis uses simulator records and official goal predicates, without manual video annotation or LLM/API-based evaluation.
Using simulator contacts recorded at 20 Hz, contact denotes palm or finger contact with a target; observed grasp requires both fingerpads to contact the same target in one frame, without requiring lifting or sustained contact. 
All percentages shown in the figure use the total number of rollouts for the corresponding adapter and suite as the denominator.
Rollouts satisfying the official success criterion remain successful even if no grasp is observed.
We assign each failed rollout to exactly one category:
\begin{itemize}
    \item \textbf{Grasp:} At least one recorded frame shows both
    fingerpads simultaneously contacting the same target object,
    but the task fails. An observed grasp therefore occurs
    without eventual task completion.

    \item \textbf{Contact, no grasp:} The gripper contacts a target
    object, but no observed grasp occurs and the task fails.
    Contact is established without satisfying the bilateral
    fingerpad-contact criterion.

    \item \textbf{No contact:} The task fails without any recorded
    gripper contact with a target object throughout the rollout.
\end{itemize}

\begin{table}[!t]
    \centering
    \caption{\textbf{Task success conditioned on observed grasp.}
    Using the same evaluation rollouts as \Cref{fig:failure_mode},
    we report success rates (\%) among rollouts with an observed
    grasp.}
    \label{tab:success_given_grasp}
    \footnotesize
    \begin{tabular}{l|ccc}
        \toprule
        Method & Spatial & Goal & Long \\
        \midrule
        LoRA~\cite{hu2022lora}     & 68.9 & 79.4 & 47.0 \\
        GraLoRA~\cite{jung2025gralora}  & 72.2 & 78.2 & 42.5 \\
        RandLoRA~\cite{albert2025randlora} & 76.2 & 80.6 & \textbf{52.0} \\
        MokA~\cite{NEURIPS2025_c8d606e3}     & 74.0 & 81.8 & 51.5 \\
        ABBA~\cite{singhal2026abba}     & 78.4 & 79.3 & 51.1 \\
        \midrule
        \rowcolor[gray]{0.95}

        \ours    & \textbf{82.4} & \textbf{87.2} & 50.0 \\
        \bottomrule
    \end{tabular}
\end{table}

Our method has the lowest proportion of failures with observed grasp in Spatial (14.2\%) and Goal (10.4\%) across all six adapters.
Its advantage is less uniform in the other categories: ABBA and MokA have fewer contact-only failures in Spatial, while LoRA and RandLoRA have fewer no-contact failures in Goal.
Nevertheless, our method achieves the lowest overall failure rate in both.
The overall gains in Spatial and Goal are thus associated with a consistent reduction in failures with an observed grasp, while improvements in the other failure categories vary across baselines.

Across all six adapters, approximately two-thirds of failed Long rollouts contain an observed grasp. 
Although our method has the fewest no-contact failures (1.8\% of all rollouts), its failures with observed grasp remain at 39.6\%, compared with 38.0--38.6\% for ABBA, RandLoRA, and MokA.
The advantage observed in Spatial and Goal therefore does not extend uniformly to Long.
Since grasping any one target suffices for our indicator, this pattern highlights a remaining gap between interacting with one object and completing the full task.

To complement the failure composition, \Cref{tab:success_given_grasp} reports the task success rate among rollouts with an observed grasp.
\ours achieves the highest rates in Spatial (82.4\%) and Goal (87.2\%), exceeding the strongest baseline in each suite by 4.0\%p and 5.4\%p, respectively.
These results support an advantage in completing tasks among rollouts with an observed grasp in these two suites.
This advantage does not consistently extend to Long, where \ours achieves 50.0\%, compared with 52.0\% for RandLoRA.

\end{document}